\documentclass[10pt,letterpaper]{article}
\usepackage[T1]{fontenc}
\usepackage{amsmath,amssymb,mathpazo,courier,helvet,microtype,tikz,booktabs,enumitem,fancyhdr,titlesec,balance}
\usepackage[letterpaper,left=54bp,right=54bp,top=55bp,bottom=51bp,headheight=30bp,headsep=7bp,footskip=26bp]{geometry}
\usetikzlibrary{arrows.meta}
\definecolor{ink}{HTML}{102F4B}
\definecolor{pine}{HTML}{006D69}
\definecolor{cold}{HTML}{214E70}
\definecolor{slate}{HTML}{465D6D}
\definecolor{ice}{HTML}{DFEBF1}
\definecolor{mist}{HTML}{F3F7F9}
\definecolor{gridline}{HTML}{C6D7DF}
\definecolor{wash}{HTML}{EDF4F6}
\usepackage[bookmarksnumbered=true,colorlinks=true,linkcolor=pine,urlcolor=pine,breaklinks=true,
 pdftitle={Beyond Top-K: Adaptive Spatiotemporal Summaries for Long-Video Attention},pdfauthor={Omar Ramadan and Sam Siavoshian}]{hyperref}
\input{glyphtounicode}\pdfgentounicode=1
\newcommand{\back}[2]{\hyperref[#1]{#2}}

\newcommand{\ct}[2]{\back{bib#2}{#2}}
\newcommand{\src}[2]{[\ct{#1}{#2}]}
\newcommand{\hd}[1]{\par\addvspace{5pt}\noindent\textbf{#1.}\enspace\ignorespaces}
\newcommand{\sep}{\hspace{3pt}\textcolor{slate}{\textbar}\hspace{3pt}}
\newcommand{\nav}[2]{\hyperref[s:#1]{\textcolor{black}{#1\,#2}}}
\renewcommand{\headrule}{\hbox to\headwidth{\color{gridline}\leaders\hrule height .5pt\hfill}}
\titleformat{\section}{\sffamily\bfseries\Large\raggedright\color{ink}}{\thesection}{.55em}{}
\titleformat{\subsection}{\sffamily\bfseries\fontsize{11.4}{13.6}\selectfont\raggedright\color{ink}}{\thesubsection}{.58em}{}
\titlespacing*{\section}{0pt}{10pt plus 2pt minus 1pt}{5pt}
\titlespacing*{\subsection}{0pt}{8pt plus 1pt minus 1pt}{4pt}
\newcommand{\sect}[2]{\section{#2}\label{s:#1}}
\newcommand{\fcap}[3]{\refstepcounter{figure}\label{#1}\par\smallskip\noindent{\footnotesize\textbf{Figure \thefigure. #2.} #3\par}}
\newcommand{\tcap}[3]{\refstepcounter{table}\label{#1}\noindent{\footnotesize\textbf{Table \thetable. #2.} #3\par}\vspace{4pt}}
\newenvironment{tab}[1]{\small\setlength{\tabcolsep}{2.4pt}\noindent\begin{tabular*}{\linewidth}{@{\extracolsep{\fill}}#1@{}}\toprule}{\bottomrule\end{tabular*}\par}
\newcommand{\nm}{\mathrm{NMSE}}
\newcommand{\KL}{D_{\mathrm{KL}}}
\newcommand{\sm}{\mathrm{softmax}}
\newcommand{\R}{\mathbb R}
\newcommand{\smalllist}{\setlist{nosep,leftmargin=14pt,topsep=4pt,itemsep=3pt}}
\smalllist
\newcommand{\mathskip}{\setlength{\abovedisplayskip}{5pt plus 1pt}\setlength{\belowdisplayskip}{5pt plus 1pt}\setlength{\abovedisplayshortskip}{3pt}\setlength{\belowdisplayshortskip}{3pt}}
\begin{document}

% Section source: cover
\thispagestyle{plain}
\begingroup
\centering
\vspace*{-14bp}
{\fontsize{18.5}{21}\selectfont\bfseries\color{ink}Beyond Top-K: Adaptive Spatiotemporal\\Summaries for Long-Video Attention\par}
\vspace{6bp}
{\fontsize{13.5}{16}\selectfont Omar Ramadan\textsuperscript{1}\qquad Sam Siavoshian\textsuperscript{2}\par}
\vspace{3bp}
{\fontsize{9.9}{12}\selectfont \textsuperscript{1}Johns Hopkins Whiting School of Engineering\quad
\textsuperscript{2}Independent Researcher\quad Correspondence: \href{mailto:oramada1@jh.edu}{\texttt{\bfseries oramada1@jh.edu}}\par}
\vspace{5bp}
{\small\sffamily\bfseries\href{https://github.com/oramada/subquadratic-video-attention}{GitHub (reference code and data)}\hspace{10bp}{\color{slate}\textnormal{\textbar}}\hspace{10bp}\href{https://huggingface.co/SunsetOnCordoba/subquadratic-video-attention-ltx-2.5}{Hugging Face (LTX-2.5 weights)}\par}
\vspace{6bp}
\setlength{\fboxsep}{10bp}
\newcommand{\rowtitle}[2]{\par\vspace{5bp}\noindent\makebox[122bp][l]{\bfseries\color{ink}#1}{\color{slate}#2}\par\vspace{4bp}}
\colorbox{wash}{\begin{minipage}{484bp}
{\fontsize{10.15}{12.25}\selectfont
\textbf{\color{ink}Abstract.} Extending a $640\times384$ video from one minute to two increases the number of query--key pairs per head per layer from 1.89 billion to 7.51 billion in our model. Of these, 3.75 billion cross the one-minute boundary. How closely can we reproduce dense attention when only a fraction of the pairs receive individual scores in the final sum? We rank all 86,640 keys for each sampled query. Keeping only the top 3,072 gives a normalized mean squared error (NMSE) of 0.15878. Holding that selection fixed and adding 256 summaries of the remaining keys reduces NMSE to 0.00816, a factor of 19.5. With 512 individual keys and 256 summaries, NMSE is 0.03058. We retrieve individual keys by content and let each query partition the remaining keys in space and time. For a fixed partition, our centroid approximation minimizes reverse KL divergence to dense attention among distributions uniform within each cell. On a separate two-minute recording, balanced flat retrieval with 512 keys and at most 2,304 adaptive summaries gives NMSE 0.01138 across 48 layers. With balanced construction, fixed budgets and fixed head width, recursive retrieval and refinement take $O(N\log N)$ work per layer. At fixed budgets, synthetic NMSE rises from 0.0416 at one minute to 0.1478 at four.\par}
\vspace{6bp}
\refstepcounter{figure}\label{fig:clips}
\noindent\resizebox{\linewidth}{!}{
% Figure: interaction-map
\begin{tikzpicture}[x=1bp,y=1bp,inner sep=0pt,font=\sffamily\small,text=ink]
\path[use as bounding box] (0,0) rectangle (498,73);
\fill[white] (0,0) rectangle (498,73);
\node[anchor=west,font=\sffamily\bfseries\small] at (7,65) {Two minutes $\cdot$ Pairs per head per layer};
\node[anchor=west,font=\sffamily\bfseries\small] at (257,65) {Full-context attention NMSE $\cdot$ Top 3,072 fixed};
\draw[gridline] (249,4)--(249,69);
\node[anchor=west,text=slate,font=\sffamily\footnotesize] at (7,49){Query time};
\node[text=slate,font=\sffamily\footnotesize] at (114,49){Keys in minute 1};
\node[text=slate,font=\sffamily\footnotesize] at (198,49){Keys in minute 2};
\node[anchor=west] at (7,32){Minute 1};
\node[anchor=west] at (7,13){Minute 2};
\foreach \cx/\cy/\fillcol/\fg/\num in {114/32/ice/ink/1.887,198/32/pine/white/1.877,114/13/pine/white/1.877,198/13/ice/ink/1.866}{
\fill[\fillcol] (\cx-41,\cy-8.6) rectangle (\cx+41,\cy+8.6);
\node[text=\fg,font=\sffamily\bfseries\small] at (\cx,\cy) {\num\,B};}
\node[anchor=west] at (257,43){Omit the rest};
\node[anchor=west] at (257,18){+ 256 summaries};
\fill[cold] (340,37) rectangle (442,49);
\fill[pine] (340,12) rectangle (345.239,24);
\draw[slate,thin] (340,7)--(340,54);
\node[anchor=east,text=cold,font=\sffamily\bfseries\small] at (491,43){0.15878};
\node[anchor=east,text=pine,font=\sffamily\bfseries\small] at (491,18){0.00816};
\end{tikzpicture}%
}\par
\vspace{5bp}
{\sffamily\small
\noindent\foreach \t in {0,20,40,60}{\makebox[118bp]{\bfseries\color{pine}\t\ s}\ifnum\t<60\hfill\fi}\par
\vspace{3bp}{\color{gridline}\hrule}
\rowtitle{(a) Lighthouse}{The walker recedes as more of the shoreline comes into view.}
\includegraphics[width=118bp]{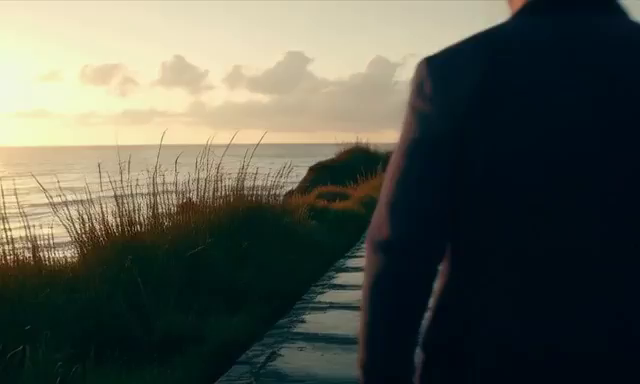}\hfill\includegraphics[width=118bp]{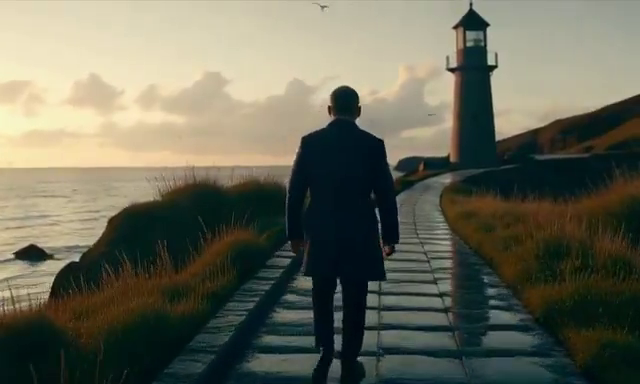}\hfill\includegraphics[width=118bp]{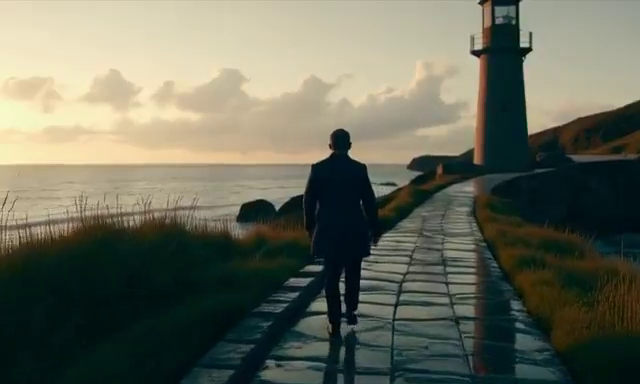}\hfill\includegraphics[width=118bp]{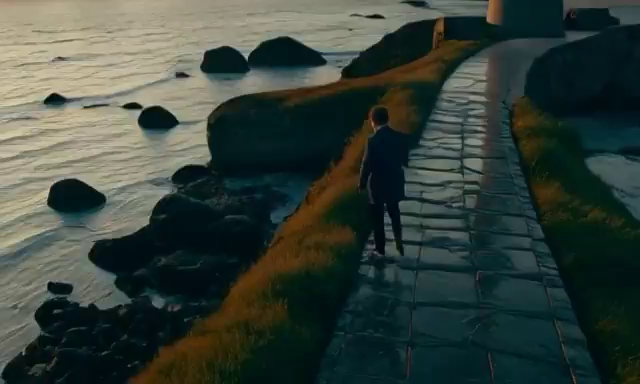}
\rowtitle{(b) Cherry blossoms}{The mountain emerges from behind the flowering branches.}
\includegraphics[width=118bp]{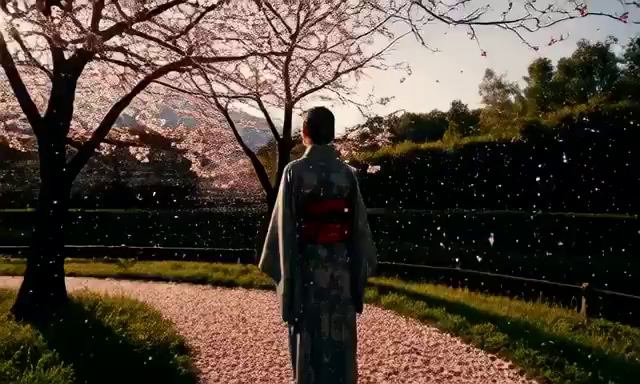}\hfill\includegraphics[width=118bp]{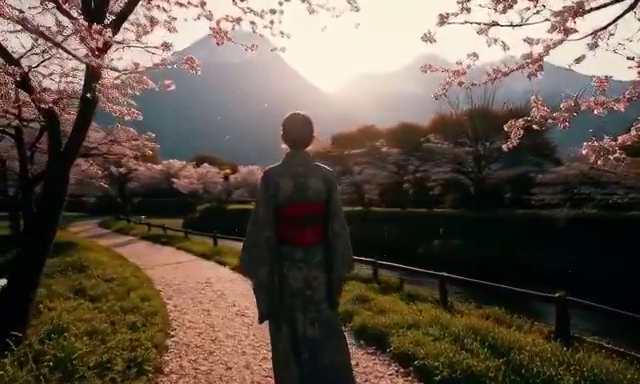}\hfill\includegraphics[width=118bp]{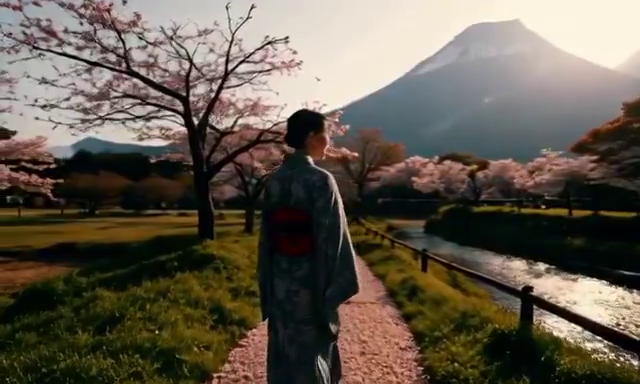}\hfill\includegraphics[width=118bp]{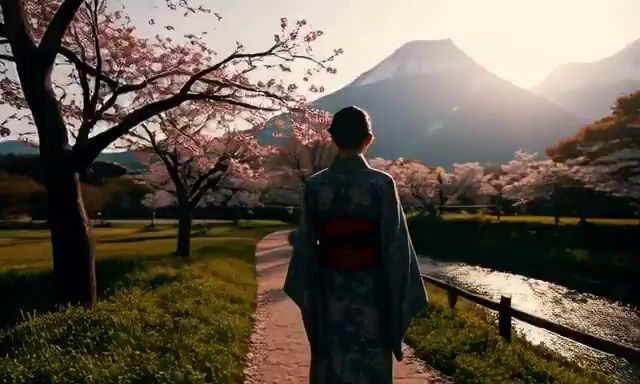}
\rowtitle{(c) Jellyfish}{The view shifts from the stone arches to the water below.}
\includegraphics[width=118bp]{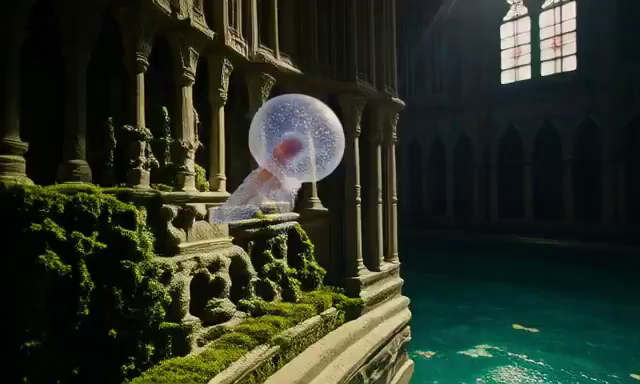}\hfill\includegraphics[width=118bp]{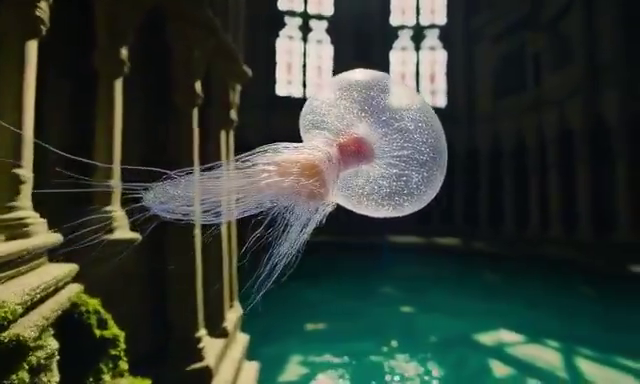}\hfill\includegraphics[width=118bp]{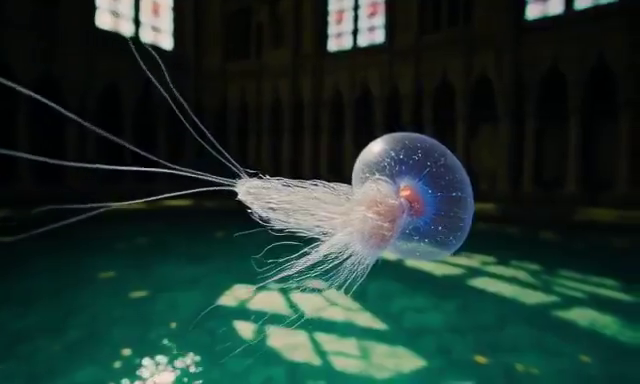}\hfill\includegraphics[width=118bp]{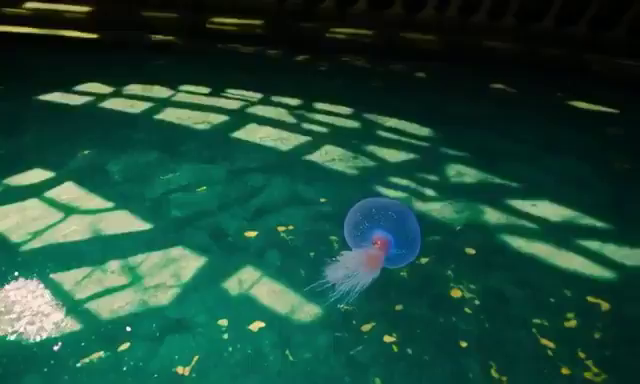}\par}
\vspace{6bp}
{\fontsize{9.6}{11.6}\selectfont\textbf{\color{ink}Figure 1. Full-context attention and one-minute generations.} Teal cells count pairs across the minute boundary in a two-minute shot. The bars pool error over sampled queries against the full sequence. Each row of frames shows a separate continuous one-minute generation.\par}
\end{minipage}}\par
\endgroup

\twocolumn
\raggedbottom\mathskip\clubpenalty=6000\widowpenalty=6000

% Section source: intro
\sect{1}{Introduction}
A minute of video at $640\times384$ resolution contains 43,440 tokens in our model. Extending the shot to two minutes nearly quadruples the number of query--key pairs in each head of each layer, from 1.89 billion to 7.51 billion. Nearly half of those pairs connect a token in the first minute to one in the second (Figure~\ref{fig:clips}). Processing the two halves independently removes all 3.75 billion such pairs.

In Figure~\ref{fig:clips}a the walker's coat fills much of the opening frame. By 60 seconds the walker occupies a small part of the path. Dense attention would let a query on the distant walker draw on both the opening view and many patches of coastline in a single layer.

A sliding window limits how far a query can reach. Searching by content lets a query find a match anywhere in the shot. For a fixed number of keys, keeping the highest scores retains the most attention mass. How closely does the resulting weighted average reproduce the dense output?

We first remove search error from the comparison. For each sampled query on two-minute inputs, we rank all 86,640 keys in its head. We keep the same 3,072 highest-scoring keys and change only the treatment of the other 83,568. Discarding them gives a normalized mean squared error (NMSE) of 0.15878. Representing them with 256 block summaries reduces NMSE to 0.00816, a factor of 19.5. The pair count motivates the comparison. We pool output error across sampled queries against all keys, without separating pairs by temporal distance.

With only 512 individual keys and 256 summaries, NMSE is 0.03058, a factor of 5.2 below that of the top 3,072 alone. The final sum uses one sixth as many individual keys and one quarter as many terms. Both methods still rank all 86,640 keys.

Why can fewer matches give a better answer? Dropping keys has two effects. Their values disappear from the weighted average, and the weights of the remaining keys increase to sum to one. A summary can correct both effects by estimating how much weight a group receives and what values it contributes.

This leaves two decisions for each query. Which patches warrant individual scores, and how finely should we represent the rest of the video? We use a content index for the first decision and a tree over space and time for the second (Figure~\ref{fig:architecture}). We subtract each retrieved key from the regions that contain it. A query can then refine the area around a match while representing much of the background with a few large groups. A second query can use the same tree to resolve a different part of the scene.

\medskip\noindent\begin{minipage}{\linewidth}We make three contributions.\nopagebreak
\begin{itemize}[label=\textcolor{pine}{\small\textbullet}]
\item \textbf{A query-dependent representation of the full video.} We combine individual matches and regional summaries in one softmax. Each key contributes to one term, either individually or through a summary. Different queries can represent the same region at different resolutions.
\item \textbf{An analysis of accuracy and computational cost.} We prove reverse-KL optimality for a fixed partition. With selection fixed, we identify the equal-cost splits of distinct cells that minimize reverse KL in one round. We bound output error and analyze time and memory at fixed budgets.
\item \textbf{An evaluation from attention layers to generation.} We compare approximations on identical inputs, measure the cost of search and refinement, and trace a change in the summary rule and budget through denoising. We distinguish the cost of the final sum from the work required to construct it.
\end{itemize}\end{minipage}

On a separate two-minute recording, balanced flat retrieval with adaptive summaries gives NMSE 0.01138 across 48 layers. Changing the summary rule and budget in 120 of 528 attention calls reduces final latent NMSE by 81\% in a 97-frame generation. A continuous one-minute generation demonstrates feasibility with all 181 latent times present at each update.

% Section source: related
\sect{2}{Related Work}
\subsection{Video Transformers}
Self-attention lets a transformer combine information from any pair of positions in a sequence~\src{attention}{1}. In a video diffusion transformer~\src{ltx}{2}, a position corresponds to a patch of the latent video. The model updates this grid repeatedly. A change to the attention output in one layer can therefore affect which patches match in subsequent layers and denoising steps. We evaluate both the output of a single layer on recorded inputs and the result of a complete generation.

\subsection{Efficient and Subquadratic Attention}
FlashAttention~\src{flash}{3} tiles exact attention to reduce memory traffic and avoid storing the full score matrix. It still evaluates every pair. Linear attention~\src{linear}{18} changes the similarity function so that a sum over keys and values can be reused across queries. Our approximate search ranks candidates by the original logits.

Routing Transformers~\src{routing}{5} use content clusters to restrict attention. MoBA~\src{moba}{6} selects blocks, and Native Sparse Attention~\src{nsa}{7} combines compressed, selected and local representations. Fast multipole methods~[\ct{fmm}{10}, \ct{fast}{11}] evaluate some interactions directly and aggregate others at multiple resolutions. In video, the closest match in content may lie far from the query in space and time. We use content to find candidate matches and geometry to group the remaining keys.

\subsection{Efficient Spatiotemporal Attention}
Sliding Tile Attention~\src{sta}{4} restricts computation to nearby video tiles. Veda~\src{veda}{13} learns to select tiles from dense attention. A different line of work estimates what skipped blocks would have contributed. SVG-EAR~\src{ear}{12} uses cluster centroids and routes blocks to exact evaluation according to estimated compensation error and cost. PQRS~\src{pqrs}{16} lets each query select clusters and summarizes those it skips. DecoupAttn~\src{decoup}{17} groups keys by semantic similarity and corrects blocks chosen offline by position. GlanceAttn~\src{glance}{19} uses a representative query to weight keys and values in each skipped block.

The representation accepts arbitrary selected indices within a region. In practice the probes and paths constrain which keys a query can retrieve. The retrieved positions need not coincide with a block, a cluster or a node of the tree. Subtracting their contributions from the regional statistics lets the query change the partition without changing the selected keys. The paired experiments use this property to isolate the effect of grouping.

% Section source: problem
\sect{3}{Preliminaries and Problem Formulation}
\subsection{Notation and Video Representation}
Let $T$ denote the number of latent time steps and $H\times W$ the spatial grid at each step. Flattening the grid gives $N=THW$ tokens. For one attention head of width $d$, the query, key and value at position $i$ are $q_i,k_i,v_i\in\R^d$.

Video time indexes positions within a shot. A denoising step updates the entire shot. For a whole number $s$ of seconds at 24 frames per second, including both endpoints gives $24s+1$ frames. The encoder maps these to $T=3s+1$ latent times. At full resolution, $H=12$ and $W=20$ (Table~\ref{t:grid}).
\begin{table}[htb]
\tcap{t:grid}{Sequence length at full resolution}{Pairs count directed comparisons per head per layer. The four-minute grid is synthetic.}
\begin{tab}{rrrrr}
Seconds & Frames & $T$ & $N$ & Pairs\\\midrule
4 &97 &13 &3,120&9.73 M\\
10 &241&31 &7,440&55.35 M\\
60 &1,441&181 &43,440&1.89 B\\
120 &2,881&361 &86,640&7.51 B\\
240 &5,761&721 &173,040&29.94 B\\
\end{tab}
\end{table}

\subsection{Standard Spatiotemporal Self-Attention}
For a query $q_i$, the logit $\ell_{ij}$ measures its match to key $k_j$. Dense attention~\src{attention}{1} returns
\begin{equation}\label{eq:dense}
 y_i=\frac{\sum_{j=1}^N e^{\ell_{ij}}v_j}{\sum_{j=1}^N e^{\ell_{ij}}},
 \qquad \ell_{ij}=q_i^\top k_j/\sqrt d .
\end{equation}
The attention is bidirectional. Each key can precede or follow the query in the shot.

% Figure: overview
\begin{figure*}[t]
\centering
% Figure: architecture
\begin{tikzpicture}[x=1bp,y=1bp,font=\sffamily\footnotesize,inner sep=0,text=ink,
 flow/.style={-{Stealth[length=3bp,width=3.4bp]},draw=slate,line width=.72bp},
 head/.style={font=\sffamily\bfseries\small,anchor=west},
 blk/.style={draw=gridline,fill=mist,minimum height=22bp,minimum width=83bp,align=center},
 note/.style={text=slate,align=center}]
\path[use as bounding box] (0,0) rectangle (504,323);
\definecolor{query}{HTML}{A55300}
\definecolor{focus}{HTML}{FECE50}
\draw[gridline](138,160)--(138,322) (349,160)--(349,322) (0,152)--(504,152);
\node[head] at (0,316){(a) Video tokens};
\node[head] at (147,316){(b) Two decisions for each query};
\node[head] at (358,316){(c) Multi-head output};
% Oblique slices of a space-time volume.
\foreach \i/\u/\v in {0/1/3,1/3/1,2/1/2,3/2/0,4/0/0}{
 \begin{scope}[shift={({4+26*\i},223)},x={(4.6bp,3.1bp)},y={(0bp,11.4bp)}]
 \fill[ice](0,0) rectangle(5,5);
 \foreach \k in {0,...,5}{\draw[white,line width=.5bp](0,\k)--(5,\k) (\k,0)--(\k,5);}
 \draw[slate,line width=.48bp](0,0)--(5,0)--(5,5)--(0,5)--cycle;
 \ifnum\i<4 \fill[cold] (\u,\v) -- ++(1,0)--++(0,1)--++(-1,0)--cycle;
 \else \fill[query] (3,3)--++(1,0)--++(0,1)--++(-1,0)--cycle;\fi
 \end{scope}}
\draw[flow](4,215)--(131,215);
\node[fill=white,inner xsep=4bp] at (67,215){Time};
\fill[cold] (5,198) rectangle (13,206);
\node[anchor=west] at (18,202){Retrieved key};
\fill[query] (5,184) rectangle (13,192);
\node[anchor=west] at (18,188){Late query};
\node[note,anchor=west] at (4,167){One grid of $T\times H\times W$ tokens};
% Each head uses the geometry and its own content index.
\node[blk,minimum width=174bp,minimum height=16bp] (in) at (243,296){Projected $q_i$, keys and values for one head};
\draw[flow](192,288)--(192,280);
\draw[flow](294,288)--(294,280);
\node[blk,fill=ice] (a) at (192,269){\textbf{Content index}\\Probe and rerank};
\node[blk,fill=pine!8] (b) at (294,269){\textbf{Video tree}\\Accumulate sums};
\node[blk,fill=ice] (c) at (192,237){\textbf{Selected keys}\\Keep exact scores};
\node[blk,fill=pine!8] (d) at (294,237){\textbf{Residual cells}\\Subtract selections};
\draw[flow](a)--(c);\draw[flow](b)--(d);
\draw[flow,draw=cold](c)--node[midway,above=1bp]{$S_i$}(d);
\node[blk,fill=pine!8] (e) at (294,205){\textbf{Refine}\\Split by priority};
\draw[flow](d)--(e);
\node[fill=ink,text=white,minimum width=189bp,minimum height=22bp,align=center] (f) at (243,172){\textbf{One softmax per head}\\Individual $\ell_j$ and regional $\bar\ell_r+\log c_r$};
\draw[flow](c)--(192,183);\draw[flow](e)--(294,183);
\node[note,fill=white,inner sep=1bp] at (192,206){Original values};
% Three heads use different cuts of the same spatial slice.
\node[note] at (430,297){Shared tree geometry};
\foreach \t/\y/\xa/\xb/\xk/\yk/\xj/\yj in {1/274/1/4/0/1/4/0,2/243/1/5/3/2/5/1,3/212/2/5/1/0/3/1}{
 \node[anchor=west] at (358,\y){Head \t};
 \begin{scope}[shift={(391,\y-10)},x=9bp,y=6.7bp]
 \fill[pine!10](0,0) rectangle (6,3);
 \draw[pine,line width=.55bp](0,0)rectangle(6,3) (3,0)--(3,3) (\xa,0)--(\xa,3) (\xb,0)--(\xb,3);
 \ifnum\t=1 \draw[pine](0,1)--(3,1) (3,2)--(6,2);\fi
 \ifnum\t=2 \draw[pine](0,1)--(3,1) (3,1)--(6,1) (3,2)--(6,2) (4,2)--(4,3);\fi
 \ifnum\t=3 \draw[pine](0,2)--(3,2) (3,1)--(5,1) (3,2)--(5,2);\fi
 \foreach \xx/\yy in {\xk/\yk,\xj/\yj}{\filldraw[fill=cold,draw=white,line width=.42bp](\xx,\yy) rectangle ++(1,1);}
 \end{scope}
 \draw[flow](448,\y)--(461,\y);
 \node at (470,\y){$\hat y_{\t}$};
 \draw[slate,line width=.75bp](480,\y)--(495,\y);}
\draw[flow](495,274)--(495,184);
\node[fill=ink,text=white,minimum width=145bp,minimum height=22bp,align=center] at (431,172){Concatenate all 32 heads\\\textbf{Frozen output projection}};
% The same illustrative slice under three different representation budgets.
\foreach \xx/\ttl/\w/\msg in {0/Dense attention/{86,640 terms}/All keys scored individually,174/Selected keys only/{512 terms}/Other keys omitted,348/Hierarchical attention/{At most 2,816 terms}/Other keys grouped at variable resolution}{
 \node[head] at (\xx,140){\ttl};
 \node[text=pine,font=\sffamily\bfseries\small] at (\xx+78,22){\w};
 \node[note] at (\xx+78,8){\msg};}

% Figure: mosaic
\begin{scope}[shift={(0,34)},x=7.8bp,y=7.8bp]
\node[anchor=south west] at (0,0){\includegraphics[width=156bp]{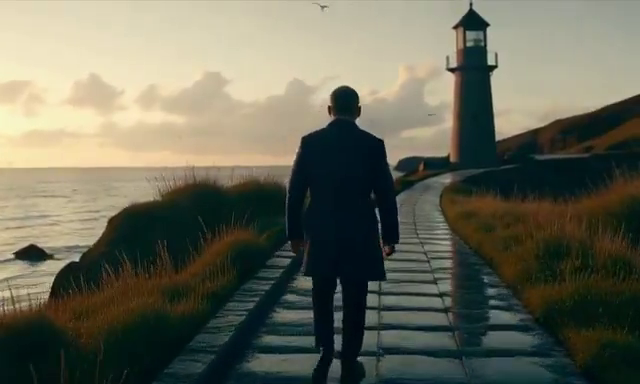}};
\draw[white,opacity=.56,line width=.34bp] (0,0) grid[step=7.8bp] (20,12);
\end{scope}
\begin{scope}[shift={(174,34)},x=7.8bp,y=7.8bp]
\fill[mist](0,0) rectangle(20,12);\draw[gridline,line width=.34bp] (0,0) grid[step=7.8bp] (20,12);
\begin{scope}\clip (2,5) rectangle ++(1,1);\node[anchor=south west] at(0,0){\includegraphics[width=156bp]{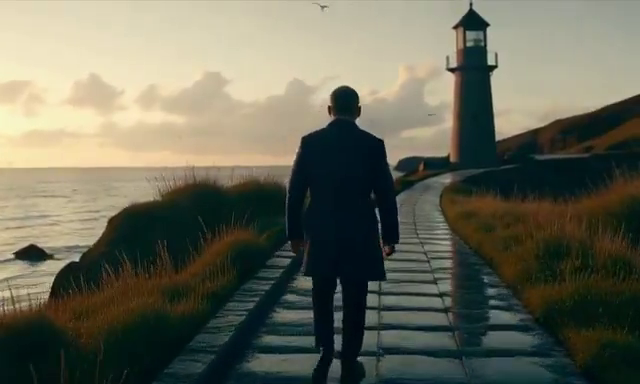}};\end{scope}
\draw[ink,line width=1.5bp](2,5) rectangle ++(1,1);\draw[focus,line width=.93bp](2,5) rectangle ++(1,1);
\begin{scope}\clip (8,4) rectangle ++(1,1);\node[anchor=south west] at(0,0){\includegraphics[width=156bp]{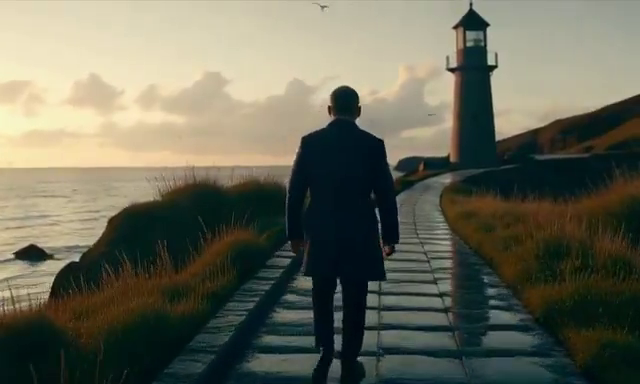}};\end{scope}
\draw[ink,line width=1.5bp](8,4) rectangle ++(1,1);\draw[focus,line width=.93bp](8,4) rectangle ++(1,1);
\begin{scope}\clip (9,7) rectangle ++(1,1);\node[anchor=south west] at(0,0){\includegraphics[width=156bp]{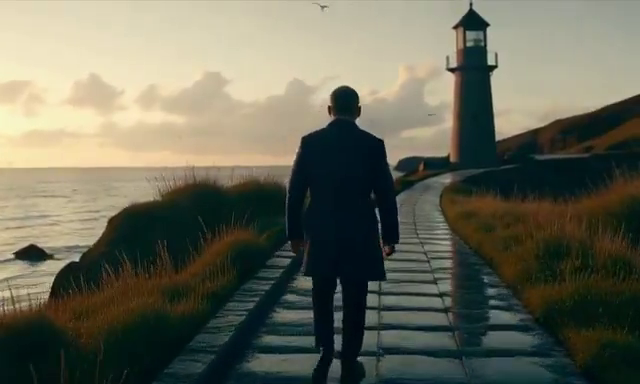}};\end{scope}
\draw[ink,line width=1.5bp](9,7) rectangle ++(1,1);\draw[focus,line width=.93bp](9,7) rectangle ++(1,1);
\begin{scope}\clip (10,3) rectangle ++(1,1);\node[anchor=south west] at(0,0){\includegraphics[width=156bp]{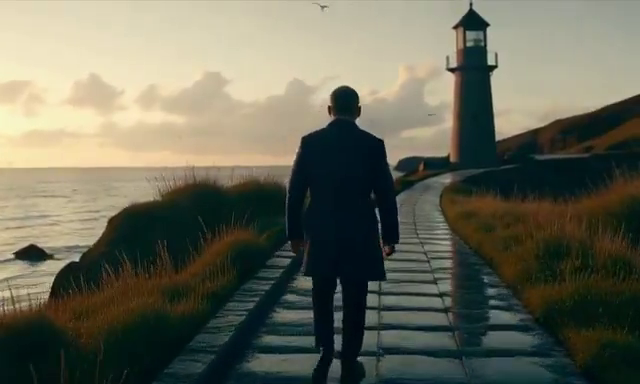}};\end{scope}
\draw[ink,line width=1.5bp](10,3) rectangle ++(1,1);\draw[focus,line width=.93bp](10,3) rectangle ++(1,1);
\begin{scope}\clip (15,7) rectangle ++(1,1);\node[anchor=south west] at(0,0){\includegraphics[width=156bp]{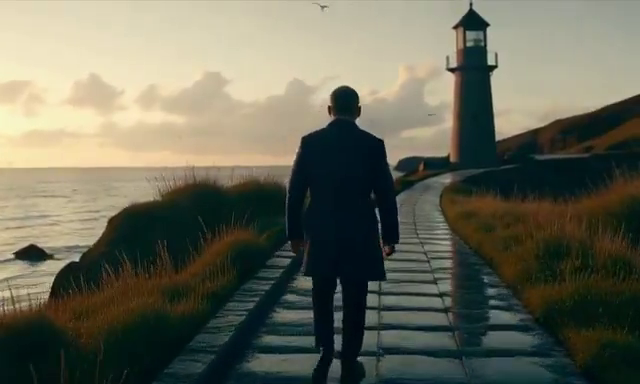}};\end{scope}
\draw[ink,line width=1.5bp](15,7) rectangle ++(1,1);\draw[focus,line width=.93bp](15,7) rectangle ++(1,1);
\begin{scope}\clip (15,9) rectangle ++(1,1);\node[anchor=south west] at(0,0){\includegraphics[width=156bp]{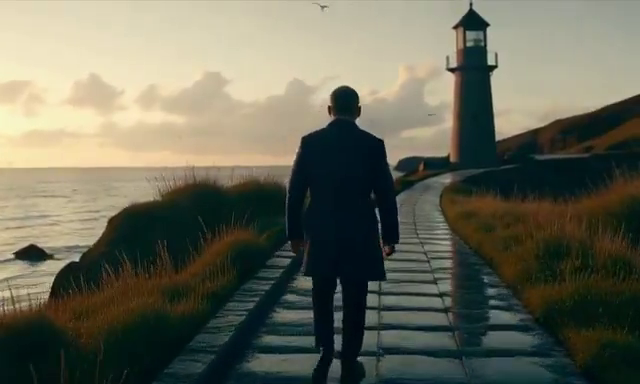}};\end{scope}
\draw[ink,line width=1.5bp](15,9) rectangle ++(1,1);\draw[focus,line width=.93bp](15,9) rectangle ++(1,1);
\begin{scope}\clip (18,5) rectangle ++(1,1);\node[anchor=south west] at(0,0){\includegraphics[width=156bp]{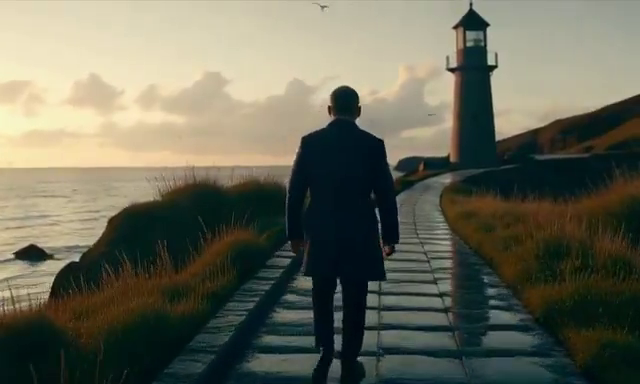}};\end{scope}
\draw[ink,line width=1.5bp](18,5) rectangle ++(1,1);\draw[focus,line width=.93bp](18,5) rectangle ++(1,1);
\end{scope}
\begin{scope}[shift={(348,34)},x=7.8bp,y=7.8bp]
\definecolor{avg}{RGB}{40,45,33}
\filldraw[fill=avg,draw=white,line width=.52bp](0,0) rectangle ++(2,3);
\definecolor{avg}{RGB}{3,21,17}
\filldraw[fill=avg,draw=white,line width=.52bp](2,0) rectangle ++(3,1);
\definecolor{avg}{RGB}{41,36,15}
\filldraw[fill=avg,draw=white,line width=.52bp](2,1) rectangle ++(3,2);
\definecolor{avg}{RGB}{162,152,125}
\filldraw[fill=avg,draw=white,line width=.52bp](0,3) rectangle ++(2,3);
\definecolor{avg}{RGB}{38,39,26}
\filldraw[fill=avg,draw=white,line width=.52bp](2,3) rectangle ++(3,1);
\definecolor{avg}{RGB}{67,74,61}
\filldraw[fill=avg,draw=white,line width=.52bp](2,4) rectangle ++(3,1);
\definecolor{avg}{RGB}{184,170,140}
\filldraw[fill=avg,draw=white,line width=.52bp](2,5) rectangle ++(1,1);
\definecolor{avg}{RGB}{107,105,84}
\filldraw[fill=avg,draw=white,line width=.52bp](3,5) rectangle ++(2,1);
\definecolor{avg}{RGB}{17,33,28}
\filldraw[fill=avg,draw=white,line width=.52bp](5,0) rectangle ++(2,3);
\definecolor{avg}{RGB}{41,58,58}
\filldraw[fill=avg,draw=white,line width=.52bp](7,0) rectangle ++(3,1);
\definecolor{avg}{RGB}{12,33,37}
\filldraw[fill=avg,draw=white,line width=.52bp](7,1) rectangle ++(1,1);
\definecolor{avg}{RGB}{32,54,54}
\filldraw[fill=avg,draw=white,line width=.52bp](8,1) rectangle ++(1,1);
\definecolor{avg}{RGB}{36,56,56}
\filldraw[fill=avg,draw=white,line width=.52bp](9,1) rectangle ++(1,1);
\definecolor{avg}{RGB}{32,52,50}
\filldraw[fill=avg,draw=white,line width=.52bp](7,2) rectangle ++(1,1);
\definecolor{avg}{RGB}{26,45,47}
\filldraw[fill=avg,draw=white,line width=.52bp](8,2) rectangle ++(1,1);
\definecolor{avg}{RGB}{52,64,63}
\filldraw[fill=avg,draw=white,line width=.52bp](9,2) rectangle ++(1,1);
\definecolor{avg}{RGB}{28,34,22}
\filldraw[fill=avg,draw=white,line width=.52bp](5,3) rectangle ++(2,3);
\definecolor{avg}{RGB}{13,29,22}
\filldraw[fill=avg,draw=white,line width=.52bp](7,3) rectangle ++(1,1);
\definecolor{avg}{RGB}{30,48,47}
\filldraw[fill=avg,draw=white,line width=.52bp](8,3) rectangle ++(1,1);
\definecolor{avg}{RGB}{31,44,45}
\filldraw[fill=avg,draw=white,line width=.52bp](9,3) rectangle ++(1,1);
\definecolor{avg}{RGB}{40,38,21}
\filldraw[fill=avg,draw=white,line width=.52bp](7,4) rectangle ++(1,1);
\definecolor{avg}{RGB}{17,35,29}
\filldraw[fill=avg,draw=white,line width=.52bp](8,4) rectangle ++(1,1);
\definecolor{avg}{RGB}{13,24,29}
\filldraw[fill=avg,draw=white,line width=.52bp](9,4) rectangle ++(1,1);
\definecolor{avg}{RGB}{9,29,24}
\filldraw[fill=avg,draw=white,line width=.52bp](7,5) rectangle ++(1,1);
\definecolor{avg}{RGB}{8,31,27}
\filldraw[fill=avg,draw=white,line width=.52bp](8,5) rectangle ++(1,1);
\definecolor{avg}{RGB}{5,21,27}
\filldraw[fill=avg,draw=white,line width=.52bp](9,5) rectangle ++(1,1);
\definecolor{avg}{RGB}{230,213,170}
\filldraw[fill=avg,draw=white,line width=.52bp](0,6) rectangle ++(2,3);
\definecolor{avg}{RGB}{191,173,141}
\filldraw[fill=avg,draw=white,line width=.52bp](2,6) rectangle ++(3,1);
\definecolor{avg}{RGB}{236,214,172}
\filldraw[fill=avg,draw=white,line width=.52bp](2,7) rectangle ++(3,2);
\definecolor{avg}{RGB}{237,225,191}
\filldraw[fill=avg,draw=white,line width=.52bp](0,9) rectangle ++(2,3);
\definecolor{avg}{RGB}{235,221,186}
\filldraw[fill=avg,draw=white,line width=.52bp](2,9) rectangle ++(3,1);
\definecolor{avg}{RGB}{229,219,189}
\filldraw[fill=avg,draw=white,line width=.52bp](2,10) rectangle ++(3,2);
\definecolor{avg}{RGB}{186,165,134}
\filldraw[fill=avg,draw=white,line width=.52bp](5,6) rectangle ++(2,3);
\definecolor{avg}{RGB}{129,113,90}
\filldraw[fill=avg,draw=white,line width=.52bp](7,6) rectangle ++(1,1);
\definecolor{avg}{RGB}{116,105,85}
\filldraw[fill=avg,draw=white,line width=.52bp](8,6) rectangle ++(1,1);
\definecolor{avg}{RGB}{21,33,38}
\filldraw[fill=avg,draw=white,line width=.52bp](9,6) rectangle ++(1,1);
\definecolor{avg}{RGB}{197,175,143}
\filldraw[fill=avg,draw=white,line width=.52bp](7,7) rectangle ++(1,1);
\definecolor{avg}{RGB}{187,166,137}
\filldraw[fill=avg,draw=white,line width=.52bp](8,7) rectangle ++(1,1);
\definecolor{avg}{RGB}{88,88,81}
\filldraw[fill=avg,draw=white,line width=.52bp](9,7) rectangle ++(1,1);
\definecolor{avg}{RGB}{202,185,155}
\filldraw[fill=avg,draw=white,line width=.52bp](7,8) rectangle ++(1,1);
\definecolor{avg}{RGB}{190,174,147}
\filldraw[fill=avg,draw=white,line width=.52bp](8,8) rectangle ++(1,1);
\definecolor{avg}{RGB}{183,169,143}
\filldraw[fill=avg,draw=white,line width=.52bp](9,8) rectangle ++(1,1);
\definecolor{avg}{RGB}{221,211,181}
\filldraw[fill=avg,draw=white,line width=.52bp](5,9) rectangle ++(2,3);
\definecolor{avg}{RGB}{221,209,178}
\filldraw[fill=avg,draw=white,line width=.52bp](7,9) rectangle ++(3,1);
\definecolor{avg}{RGB}{210,203,176}
\filldraw[fill=avg,draw=white,line width=.52bp](7,10) rectangle ++(3,2);
\definecolor{avg}{RGB}{28,42,43}
\filldraw[fill=avg,draw=white,line width=.52bp](10,0) rectangle ++(2,1);
\definecolor{avg}{RGB}{20,31,37}
\filldraw[fill=avg,draw=white,line width=.52bp](10,1) rectangle ++(1,1);
\definecolor{avg}{RGB}{44,55,55}
\filldraw[fill=avg,draw=white,line width=.52bp](11,1) rectangle ++(1,1);
\definecolor{avg}{RGB}{21,33,38}
\filldraw[fill=avg,draw=white,line width=.52bp](10,2) rectangle ++(1,1);
\definecolor{avg}{RGB}{43,53,53}
\filldraw[fill=avg,draw=white,line width=.52bp](11,2) rectangle ++(1,1);
\definecolor{avg}{RGB}{41,62,64}
\filldraw[fill=avg,draw=white,line width=.52bp](12,0) rectangle ++(3,1);
\definecolor{avg}{RGB}{57,72,68}
\filldraw[fill=avg,draw=white,line width=.52bp](12,1) rectangle ++(3,2);
\definecolor{avg}{RGB}{4,16,25}
\filldraw[fill=avg,draw=white,line width=.52bp](10,3) rectangle ++(1,1);
\definecolor{avg}{RGB}{10,23,30}
\filldraw[fill=avg,draw=white,line width=.52bp](11,3) rectangle ++(1,1);
\definecolor{avg}{RGB}{0,16,25}
\filldraw[fill=avg,draw=white,line width=.52bp](10,4) rectangle ++(1,1);
\definecolor{avg}{RGB}{7,20,28}
\filldraw[fill=avg,draw=white,line width=.52bp](11,4) rectangle ++(1,1);
\definecolor{avg}{RGB}{1,17,27}
\filldraw[fill=avg,draw=white,line width=.52bp](10,5) rectangle ++(1,1);
\definecolor{avg}{RGB}{6,20,29}
\filldraw[fill=avg,draw=white,line width=.52bp](11,5) rectangle ++(1,1);
\definecolor{avg}{RGB}{69,78,71}
\filldraw[fill=avg,draw=white,line width=.52bp](12,3) rectangle ++(3,1);
\definecolor{avg}{RGB}{73,72,59}
\filldraw[fill=avg,draw=white,line width=.52bp](12,4) rectangle ++(3,2);
\definecolor{avg}{RGB}{41,59,57}
\filldraw[fill=avg,draw=white,line width=.52bp](15,0) rectangle ++(2,3);
\definecolor{avg}{RGB}{9,29,24}
\filldraw[fill=avg,draw=white,line width=.52bp](17,0) rectangle ++(3,1);
\definecolor{avg}{RGB}{17,28,14}
\filldraw[fill=avg,draw=white,line width=.52bp](17,1) rectangle ++(3,2);
\definecolor{avg}{RGB}{52,43,19}
\filldraw[fill=avg,draw=white,line width=.52bp](15,3) rectangle ++(2,3);
\definecolor{avg}{RGB}{28,33,13}
\filldraw[fill=avg,draw=white,line width=.52bp](17,3) rectangle ++(3,1);
\definecolor{avg}{RGB}{42,37,17}
\filldraw[fill=avg,draw=white,line width=.52bp](17,4) rectangle ++(3,1);
\definecolor{avg}{RGB}{59,42,23}
\filldraw[fill=avg,draw=white,line width=.52bp](17,5) rectangle ++(1,1);
\definecolor{avg}{RGB}{59,42,17}
\filldraw[fill=avg,draw=white,line width=.52bp](18,5) rectangle ++(1,1);
\definecolor{avg}{RGB}{35,35,15}
\filldraw[fill=avg,draw=white,line width=.52bp](19,5) rectangle ++(1,1);
\definecolor{avg}{RGB}{1,19,29}
\filldraw[fill=avg,draw=white,line width=.52bp](10,6) rectangle ++(1,1);
\definecolor{avg}{RGB}{0,16,26}
\filldraw[fill=avg,draw=white,line width=.52bp](11,6) rectangle ++(1,1);
\definecolor{avg}{RGB}{2,23,32}
\filldraw[fill=avg,draw=white,line width=.52bp](10,7) rectangle ++(1,1);
\definecolor{avg}{RGB}{23,37,44}
\filldraw[fill=avg,draw=white,line width=.52bp](11,7) rectangle ++(1,1);
\definecolor{avg}{RGB}{69,74,68}
\filldraw[fill=avg,draw=white,line width=.52bp](10,8) rectangle ++(1,1);
\definecolor{avg}{RGB}{135,131,116}
\filldraw[fill=avg,draw=white,line width=.52bp](11,8) rectangle ++(1,1);
\definecolor{avg}{RGB}{40,50,46}
\filldraw[fill=avg,draw=white,line width=.52bp](12,6) rectangle ++(3,1);
\definecolor{avg}{RGB}{126,122,106}
\filldraw[fill=avg,draw=white,line width=.52bp](12,7) rectangle ++(3,2);
\definecolor{avg}{RGB}{197,190,165}
\filldraw[fill=avg,draw=white,line width=.52bp](10,9) rectangle ++(2,3);
\definecolor{avg}{RGB}{155,147,126}
\filldraw[fill=avg,draw=white,line width=.52bp](12,9) rectangle ++(3,1);
\definecolor{avg}{RGB}{160,159,141}
\filldraw[fill=avg,draw=white,line width=.52bp](12,10) rectangle ++(3,2);
\definecolor{avg}{RGB}{5,26,29}
\filldraw[fill=avg,draw=white,line width=.52bp](15,6) rectangle ++(2,1);
\definecolor{avg}{RGB}{44,57,52}
\filldraw[fill=avg,draw=white,line width=.52bp](15,7) rectangle ++(1,1);
\definecolor{avg}{RGB}{43,48,42}
\filldraw[fill=avg,draw=white,line width=.52bp](16,7) rectangle ++(1,1);
\definecolor{avg}{RGB}{153,150,128}
\filldraw[fill=avg,draw=white,line width=.52bp](15,8) rectangle ++(2,1);
\definecolor{avg}{RGB}{16,28,25}
\filldraw[fill=avg,draw=white,line width=.52bp](17,6) rectangle ++(3,1);
\definecolor{avg}{RGB}{66,65,52}
\filldraw[fill=avg,draw=white,line width=.52bp](17,7) rectangle ++(3,2);
\definecolor{avg}{RGB}{121,128,113}
\filldraw[fill=avg,draw=white,line width=.52bp](15,9) rectangle ++(1,1);
\definecolor{avg}{RGB}{185,183,158}
\filldraw[fill=avg,draw=white,line width=.52bp](16,9) rectangle ++(1,1);
\definecolor{avg}{RGB}{157,161,146}
\filldraw[fill=avg,draw=white,line width=.52bp](15,10) rectangle ++(2,2);
\definecolor{avg}{RGB}{181,179,155}
\filldraw[fill=avg,draw=white,line width=.52bp](17,9) rectangle ++(3,1);
\definecolor{avg}{RGB}{164,167,151}
\filldraw[fill=avg,draw=white,line width=.52bp](17,10) rectangle ++(3,2);
\begin{scope}\clip (2,5) rectangle ++(1,1);\node[anchor=south west] at(0,0){\includegraphics[width=156bp]{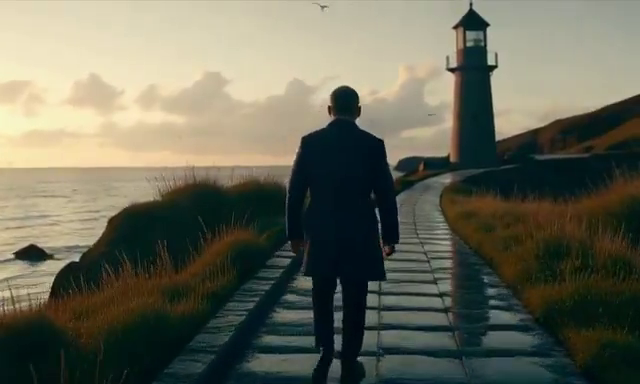}};\end{scope}
\draw[ink,line width=1.5bp](2,5) rectangle ++(1,1);\draw[focus,line width=.93bp](2,5) rectangle ++(1,1);
\begin{scope}\clip (8,4) rectangle ++(1,1);\node[anchor=south west] at(0,0){\includegraphics[width=156bp]{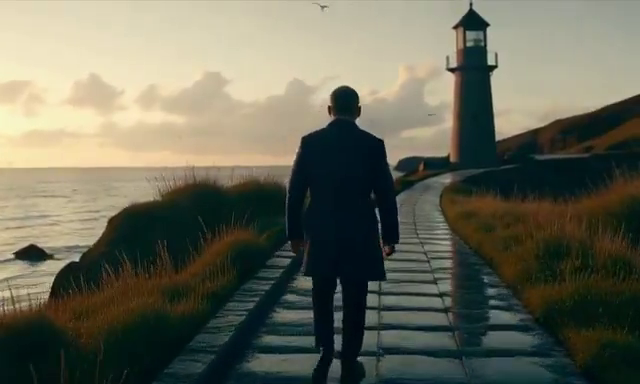}};\end{scope}
\draw[ink,line width=1.5bp](8,4) rectangle ++(1,1);\draw[focus,line width=.93bp](8,4) rectangle ++(1,1);
\begin{scope}\clip (9,7) rectangle ++(1,1);\node[anchor=south west] at(0,0){\includegraphics[width=156bp]{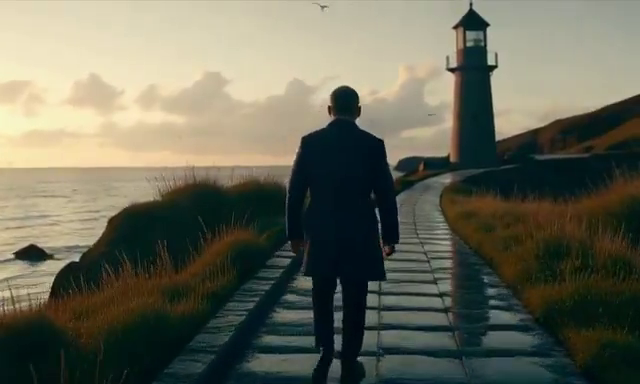}};\end{scope}
\draw[ink,line width=1.5bp](9,7) rectangle ++(1,1);\draw[focus,line width=.93bp](9,7) rectangle ++(1,1);
\begin{scope}\clip (10,3) rectangle ++(1,1);\node[anchor=south west] at(0,0){\includegraphics[width=156bp]{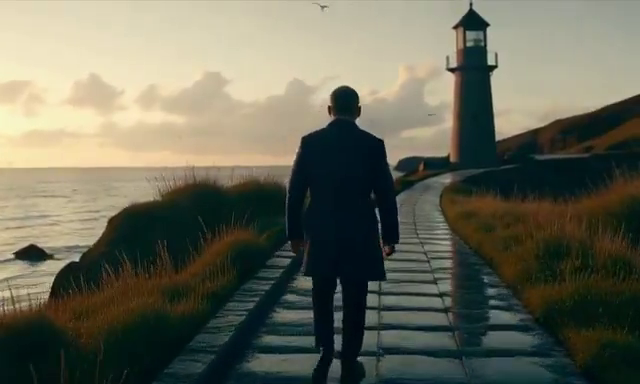}};\end{scope}
\draw[ink,line width=1.5bp](10,3) rectangle ++(1,1);\draw[focus,line width=.93bp](10,3) rectangle ++(1,1);
\begin{scope}\clip (15,7) rectangle ++(1,1);\node[anchor=south west] at(0,0){\includegraphics[width=156bp]{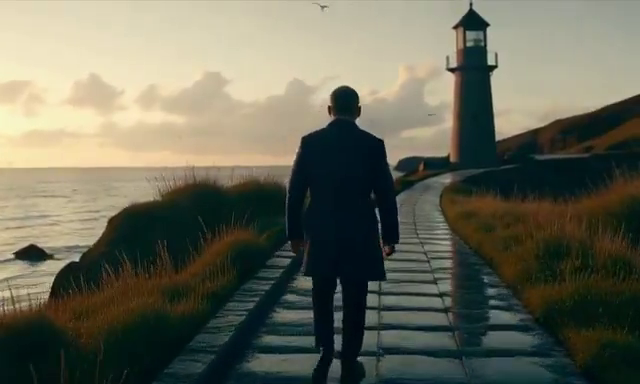}};\end{scope}
\draw[ink,line width=1.5bp](15,7) rectangle ++(1,1);\draw[focus,line width=.93bp](15,7) rectangle ++(1,1);
\begin{scope}\clip (15,9) rectangle ++(1,1);\node[anchor=south west] at(0,0){\includegraphics[width=156bp]{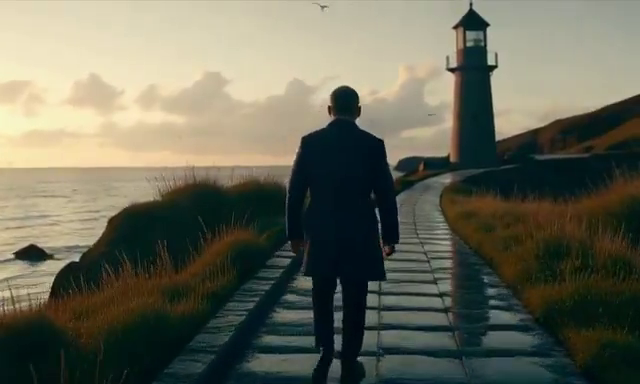}};\end{scope}
\draw[ink,line width=1.5bp](15,9) rectangle ++(1,1);\draw[focus,line width=.93bp](15,9) rectangle ++(1,1);
\begin{scope}\clip (18,5) rectangle ++(1,1);\node[anchor=south west] at(0,0){\includegraphics[width=156bp]{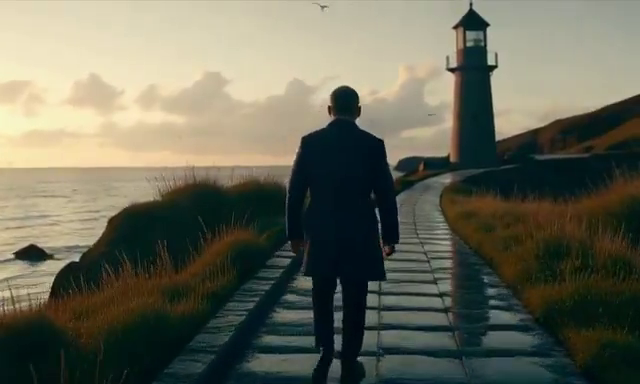}};\end{scope}
\draw[ink,line width=1.5bp](18,5) rectangle ++(1,1);\draw[focus,line width=.93bp](18,5) rectangle ++(1,1);
\end{scope}

\end{tikzpicture}%
\par
\raggedright\fcap{fig:architecture}{Hierarchical spatiotemporal attention}{(a) A late query can select keys anywhere in the shot. (b) The selected keys leave the regional sums before refinement. One softmax weights both kinds of terms. (c) Three of 32 heads illustrate different selections and partitions of the same grid. \textbf{Bottom.} The same frame illustrates three ways to represent a video. Gold outlines mark the same individual keys in the last two panels. Block colors illustrate group averages. The drawings are schematic. Counts give final terms per query and head on the two-minute grid. Candidate scoring adds work.}
\end{figure*}

\subsection{Computational Bottlenecks}
Both forming the scores and combining the values require work proportional to $N^2d$. Thus the arithmetic cost per head is
\[
 \Theta(N^2d)=\Theta(T^2H^2W^2d).
\]
Materializing all scores takes $N^2$ entries. Tiling avoids that allocation. Ranking every key before retaining the top $K$ still incurs the full score computation.

A local window trades temporal reach for fewer comparisons. An interior query with a five-second radius can see 31 latent times, or 7,440 keys. This covers 17.1\% of a one-minute shot and 8.6\% of a two-minute shot. Connecting two views twenty seconds apart requires at least four such layers.
\subsection{Problem Formulation}
Given frozen queries, keys and values, we measure the error of $\hat Y$ against dense attention $Y$ by
\[
 \nm(\hat Y,Y)=
 \frac{\sum_i\lVert\hat y_i-y_i\rVert_2^2}
 {\sum_i\lVert y_i\rVert_2^2}
\]
over the evaluated queries, assuming nonzero reference energy. Each query may use at most $K$ individual keys and $R$ summaries, and every position must belong to exactly one term. We require subquadratic work for all $N$ queries, including construction and search. We optimize reverse KL for a fixed partition. Neither retrieval nor splitting globally minimizes NMSE, and fixed budgets give no uniform accuracy guarantee.

% Section source: method
\sect{4}{Proposed Method}
\subsection{Overview and Intuition}
Figure~\ref{fig:architecture} shows how a query draws on the whole shot. Consider a region containing 24 patches. A query retrieves two of them individually. A summary of the entire region would include both patches a second time. Instead we remove their keys and values and reduce the count to 22. If both retrieved patches lie in the first half of a spatial split, the two children now represent 10 and 12 patches. A different query can keep one summary of all 24 patches.

This example separates three operations. Retrieval decides which keys receive individual scores. Refinement decides which of the remaining keys can share a score. Normalization determines the weight of every term in the output. Figure~\ref{fig:mechanism} illustrates one query in a single head.
\begin{figure*}[t]
\centering
% Figure: attention
% Full-width, 504 bp. All counts illustrate one query in a single attention head.
\begin{tikzpicture}[x=1bp,y=1bp,font=\sffamily\small,text=ink,inner sep=0pt,
 flow/.style={-{Stealth[length=3.3bp,width=3.4bp]},draw=slate,line width=.85bp},
 heading/.style={anchor=west,font=\sffamily\bfseries\small},
 note/.style={font=\sffamily\footnotesize,text=slate},
 tokenid/.style={minimum width=18.2bp,minimum height=18.2bp,fill=ice,text=ink},
 chosen/.style={tokenid,fill=cold,text=white,font=\sffamily\bfseries\small},
 parent/.style={fill=mist,draw=gridline,line width=.55bp,minimum width=75bp,minimum height=21bp},
 cell/.style={draw=pine,fill=pine!8,minimum width=43bp,minimum height=20bp,text=pine,line width=.6bp}]
\path[use as bounding box] (0,0) rectangle (504,156);
\draw[gridline] (144,5)--(144,154) (324,5)--(324,154);
\foreach \x/\lab/\head in {7/1/Retrieve by content,157/2/Refine in space and time,337/3/Normalize together}{
\node[fill=ink,circle,minimum size=13.5bp,text=white,font=\sffamily\bfseries\footnotesize] at (\x,147){\lab};
\node[heading] at (\x+11,147){\head};}
% Two adjacent regions of the initial geometric partition.
\node[note] at (33,124) {Region $A$};
\node[note] at (102,124) {Region $B$};
\foreach \n in {1,...,12}{
 \pgfmathsetmacro{\xx}{13+69*floor((\n-1)/6)+20*mod(\n-1,3)}
 \pgfmathsetmacro{\yy}{105-20*mod(floor((\n-1)/3),2)}
 \ifnum\n=2 \node[chosen] at (\xx,\yy){\n};
 \else\ifnum\n=9 \node[chosen] at (\xx,\yy){\n};
 \else \node[tokenid] at (\xx,\yy){\n};\fi\fi}
\node[note] at (68,61) {One query, 12 keys};
\node[circle,fill=ink,text=white,minimum size=20bp] (q) at (14,35){$q$};
\node[draw=cold,minimum width=49bp,minimum height=20bp,text=cold] (index) at (61,35) {Search};
\node[chosen] (s) at (108,35){2};
\node[chosen] at (128,35){9};
\draw[flow] (q)--(index);\draw[flow] (index)--(s);
\node[text=cold,font=\sffamily\bfseries\footnotesize] at (69,10) {Keep 2 and 9 separate};
% Remove each selected index from every ancestor cell before splitting.
\node[note] at (234,124) {Remove 2 and 9 from the regional sums};
\node[parent] (p) at (191,103){1, 3, 4, 5, 6};
\node[parent] (z) at (277,103){7, 8, 10, 11, 12};
\node[note] at (208,80){Split $A$};
\node[note] at (283,80){Keep $B$};
\node[cell] (u) at (173,39){1, 3};
\node[cell] (v) at (221,39){4, 5, 6};
\node[cell,minimum width=67bp] (w) at (281,39){7, 8, 10, 11, 12};
\draw[slate,line width=.85bp] (191,92)--(191,65);
\draw[flow] (191,65)-|(u.north);
\draw[flow] (191,65)-|(v.north);
\draw[flow] (257,92)--(257,65)-|(w.north);
\node[note,text=pine] at (173,16){$A_1$\, (2 keys)};
\node[note,text=pine] at (221,16){$A_2$\, (3 keys)};
\node[note,text=pine] at (281,16){$B$\, (5 keys)};
% Log-count correction turns each centroid into one softmax entry.
\node[note,anchor=west] at (333,124) {Term};
\node[note] at (422,124) {Logit};
\node[note] at (484,124) {Value};
\foreach \y/\key/\score/\val in {109/2/{\ell_2}/{v_2},93/9/{\ell_9}/{v_9}}{
 \fill[cold!9] (332,\y-7.45) rectangle (503,\y+7.45);
 \node[anchor=west,text=cold] at (339,\y) {Key \key};
 \node[text=cold] at (422,\y) {$\score$};
 \node[text=cold] at (484,\y) {$\val$};}
\foreach \y/\key/\cnt in {77/{A_1}/2,61/{A_2}/3,45/{B}/5}{
 \fill[pine!8] (332,\y-7.45) rectangle (503,\y+7.45);
 \node[anchor=west,text=pine] at (339,\y) {Cell $\key$};
 \node[text=pine] at (422,\y) {$\bar\ell_{\key}+\log \cnt$};
 \node[text=pine] at (484,\y) {$\bar v_{\key}$};}
\draw[flow] (417,37)--(417,26);
\node[fill=ink,text=white,minimum width=171bp,minimum height=21bp,font=\sffamily\small] at (417.5,15) {One softmax $\;\to\;\hat y = \sum_{m=1}^{5} p_m v'_m$};
\end{tikzpicture}%
\par
\raggedright\fcap{fig:mechanism}{How one query attends to the whole video}{Content search selects keys 2 and 9. We subtract both from their regions and use the available split on region $A$, which has higher priority. The ten remaining keys form three groups. A group of size $c_r$ enters the softmax with logit $\bar\ell_r+\log c_r$ and value $\bar v_r$. Each of the twelve keys contributes to exactly one of the five rows.}
\end{figure*}

\subsection{Proposed Attention Mechanism}
\hd{Retrieval by content}We construct a balanced index for each head. We normalize the keys and assign them to $P=512$ unit prototypes. Each key has two distinct assignments, one in each of two tables. This gives a query two ways to find a key near a cluster boundary. Each list holds at most $\lceil N/P\rceil$ keys. We recursively divide each list by content into four balanced children until a leaf holds at most $C=64$ keys.

A query ranks the prototypes by cosine similarity and probes the top $p$ lists in each table. At full resolution $p=12$. At each depth we retain up to $B_c=4$ paths per probed list. We merge the resulting leaves and remove duplicate positions to form the candidate set $F_i$.

We evaluate the original dot products in Eq.~\eqref{eq:dense} for $j\in F_i$ and keep the $K=512$ largest in $S_i$. Restoring the original vector magnitudes allows two keys with similar directions to receive different scores. Probes can miss the global maximum. Its key then contributes through a summary.

\hd{Disjoint summaries}Let $T_r$ contain the indices of a region $r$ in a tree over the video grid. The query determines which positions remain in the region and how many there are.
\begin{equation}
 U_{ir}=T_r\setminus S_i,\qquad c_{ir}=|U_{ir}| .
\end{equation}
We omit empty sets and suppress $i$ below. Let $\bar k_r$ and $\bar v_r$ be the means over $U_r$ and let $\bar\ell_r=q^\top\bar k_r/\sqrt d$. If we replace all logits in the cell by their mean, its mass and numerator become
\begin{equation}
 Z_r=c_r e^{\bar\ell_r},\qquad N_r=Z_r\bar v_r .\label{eq:mass}
\end{equation}
The count matters. Region $B$ in Figure~\ref{fig:mechanism} represents five keys. Its weight before normalization is $5e^{\bar\ell_B}$, the weight of five copies of its mean score.

For terminal cells $\mathcal L$, a single softmax gives
\begin{equation}
 \hat y =
 \frac{\sum_{j\in S}e^{\ell_j}v_j+\sum_{r\in\mathcal L}N_r}
      {\sum_{j\in S}e^{\ell_j}+\sum_{r\in\mathcal L}Z_r} .\label{eq:out}
\end{equation}
Thus a group with five keys competes with the individual matches through one logit $\bar\ell_r+\log 5$. Normalizing the two sets separately would leave their relative weights undetermined.

\subsection{Spatiotemporal Information Modeling}
Among axes with at least two positions, we split the one with greatest extent relative to $(T,H,W)$. Ties favor time, then height, then width. The lower half takes the floor of half the length. All heads and layers at the same resolution share its geometry. Each head supplies its own statistics, and each query chooses where to stop.

\hd{Choosing a split}We rank cells by the following score at each depth, starting with 64 regions at depth $d_0=6$.
\begin{align}
 \rho_r&=\log Z_r+\log(\nu_r+10^{-8}),\label{eq:priority}\\
 \nu_r&=\frac{1}{d}\sum_{a=1}^d q_a^2
          \left(\overline{k_a^2}_r-\bar k_{ra}^{\,2}\right).
\end{align}
Here $\nu_r$ estimates logit variance from the diagonal of the key covariance matrix. We split up to $B=256$ regions with highest priority per depth and finalize the rest. We stop at depth $D=16$ or when no region can split.

To see why mass and variance appear together, write $\delta_j=\ell_j-\bar\ell_r$ for deviations within a cell. Its exact unnormalized mass $Z_r^*$ satisfies
\[
 \frac{Z_r^*}{Z_r}=\frac{1}{c_r}\sum_{j\in U_r}e^{\delta_j}
 =1+\frac{1}{2c_r}\sum_{j\in U_r}\delta_j^2+
 O(\|\delta\|_\infty^3).
\]
The linear term vanishes because the deviations sum to zero. For small deviations, the mass lost by averaging is approximately half the cell mass times the logit variance. Equation~\eqref{eq:priority} uses this estimate to rank parents. Equation~\eqref{eq:mass} still uses uncorrected means and counts. A value correction addresses a different error, the first-order covariance of logits and values (Appendix~\back{A.7}{A.7}). The exact gain of a proposed split depends on the child means (Section~5.3 and Appendix~\hyperref[gain]{A.2}).

\subsection{Algorithm and Implementation}
Each node stores a count and three sums,
\[
 M_r=\sum_{j\in T_r}(1,k_j,k_j\odot k_j,v_j).
\]
We compute these statistics from the leaves up once per head. Each selected key affects only the regions on its path to the root. We accumulate its contributions along that path and subtract them when evaluating a region. Two queries can therefore use different residual sets without rescanning the grid.

Let $A_r=(Z_r,N_r)$ and let $A$ denote the running pair of total mass and weighted value. A split updates the pair by
\begin{equation}
 A\leftarrow A+\sum_{u\in\mathrm{children}(r)} A_u-A_r .
\end{equation}
Equivalently, we can accumulate only terminal contributions. The latter implementation avoids subtracting large, nearly equal quantities. We rescale partial sums by the largest logit whenever we combine them.
\begin{figure}[htb]
\noindent\textcolor{pine}{\rule{\linewidth}{.8pt}}\par
\noindent\textbf{Hierarchical attention for one query}\par
\smallskip
{\small\noindent\textit{Shared inputs.} Content index, tree and statistics $M_r$.\par
\begin{enumerate}[leftmargin=14pt,itemsep=2pt]
\item Probe both tables and deduplicate the candidate keys. Keep the top $K$ by their original logits.
\item Accumulate the selected keys' contributions to their ancestor nodes. Initialize the active cells at $d_0$.
\item For each active cell, subtract selected contributions. Skip empty cells. Rank using $Z_r$ and $\nu_r$. Form $N_r$ for reduction.
\item At depth $D$, finalize all active cells. Otherwise split at most $B$ cells with $c_r>1$ by priority and finalize the rest.
\item Repeat from step 3 on the children until no active cell remains. Return Eq.~\eqref{eq:out} on the terminal cells.
\end{enumerate}}
\noindent\textcolor{pine}{\rule{\linewidth}{.5pt}}
\end{figure}

\hd{Candidate availability}When all descendants survive, $p$ complete primary lists contain at least $p\lfloor N/P\rfloor$ distinct keys under balanced assignment. For the one-minute low-resolution grid we increase $p$ to 25. When the search prunes descendants, the list quota alone cannot ensure $K$ distinct candidates. The reference implementation raises \texttt{ValueError} if fewer than $K$ distinct candidates remain (Appendix~\back{A.1}{A.1}).

\subsection{Integration into Video Transformers}
We replace video self-attention in the distilled 22-billion-parameter LTX-2.3 transformer. Each of 48 layers supplies 32 heads of dimension 128. We retain the original projections. Heads share tree geometry and compute selections and statistics independently. We did not measure head specialization by subject. The frozen output projection combines their outputs,
\[
 \hat y_i^{\,\mathrm{out}}=W_O[\hat y_{i,1};\ldots;\hat y_{i,32}]+b_O ,
\]
where the brackets denote concatenation and the bias is zero if absent. All diffusion weights stay frozen.

\medskip\noindent\begin{minipage}{\linewidth}
{\small\textbf{What the heads share at a given resolution}\par\smallskip}
\begin{tab}{lcc}
Component & Shared & Per head\\\midrule
Tree geometry & $\checkmark$ & \\
Content index & & $\checkmark$\\
Retrieved keys & & $\checkmark$\\
Regional statistics & & $\checkmark$\\
Refinement decisions & & $\checkmark$\\
\end{tab}
\end{minipage}\par\medskip

The first eight denoising steps use a $6\times10$ grid per latent time and the last three use $12\times20$. Both resolutions span the entire duration. We cache tree geometry by grid and depth, rebuild the index when keys change, and refresh value sums when values change. Query chunks share access to all latent times.

% Section source: theory
\sect{5}{Theoretical Analysis}
\subsection{Time Complexity}
We count all $N$ queries in one head. Prototype, probe, path, branching and assignment counts, leaf capacity and refinement budgets stay fixed. We assume balanced subdivision, a bounded number of global sorts and linear assignment and packing per level. The reference code sorts twice per assignment round and again for packing. Descendant preferences have fixed fanout.

\hd{Content index}A flat index exposes $2p\lceil N/P\rceil$ padded positions per query. With fixed $P$ and $p$, reranking these candidates still costs $\Theta(N^2d)$ across the sequence. The recursive index has depth $O(\log N)$ and limits the number of positions per query to
\begin{equation}
 |F_i|\leq 2pB_cC=6{,}144\label{eq:width}
\end{equation}
at the full-resolution settings. Constructing and traversing the balanced index costs $O(Nd\log N)$ under the stated assumptions. This includes prototype scoring and reranking with fixed budgets.

\hd{Geometric tree}There are $O(N)$ occupied nodes in a binary tree that branches into two nonempty children. Building the sums costs $O(Nd)$. A query corrects at most $KD$ ancestor entries. Let $L=\sum_{j=d_0}^{D-1}\min(B,2^j)$ bound the number of splits. We evaluate at most $2^{d_0}+2L$ cells and retain at most $R=2^{d_0}+L$ summaries. For the stated budgets $L=2{,}240$. The parent rule visits at most 4,544 cells, apart from the 6,144 padded candidate slots. At most 2,304 summaries and 512 individual keys enter the final 2,816 terms. Scoring proposed splits can inspect extra children.

The total work is $O(Nd\log N)$. At fixed head width this becomes $O(N\log N)$. For fixed spatial dimensions it is $O(T\log T)$. At fixed $T$, varying $S=HW$ gives $O(S\log S)$. Scaling both spatial axes by $a$ multiplies $N$ by $a^2$, giving $O(a^2N\log(a^2N))$ work at fixed $d$ compared with $\Theta(a^4N^2)$ for dense attention. These bounds hold for fixed budgets, without an assumption of fixed error.

\subsection{Memory Complexity}
Inputs, outputs, node statistics and prototypes occupy $O(Nd)$ words if we reuse build buffers and store key indices only in leaves. Internal index nodes retain routing data. Posting each key at every level would add $O(N\log N)$ indices.

For a chunk of $b$ queries, a conservative workspace bound is $O(bd(2pB_cC+KD+2^{d_0}+2L))$. At fixed budgets and $b\le N$, total storage is $O(Nd)$. This includes squared-key sums and selected-key corrections. Exact kernels can also use linear storage, so the bound alone cannot establish a memory saving.

\subsection{Theoretical Properties and Guarantees}
\hd{Coverage and exactness}The initial regions partition the video. Removing $S_i$ makes their residual sets disjoint from the individual terms. Each split replaces one set by disjoint children with the same union. Induction gives a partition at every depth. If every residual cell has constant logits, Eq.~\eqref{eq:out} is exact. Refining to singletons always satisfies this condition.

\hd{Optimality for a fixed partition}Treat each selected key as a singleton. Write $a_j$ for the mean logit of the cell containing $j$. Equation~\eqref{eq:out} computes the mean of the original values under $\hat p=\sm(a)$. Let $p=\sm(\ell)$ and let $\hat Z,Z^*$ be the respective normalizers. For any distribution $w$ uniform within each cell, $\sum_jw_j(a_j-\ell_j)=0$. Thus
\begin{align*}
 \KL(w\|p)&=\KL(w\|\hat p)+\sum_jw_j\log\frac{\hat p_j}{p_j}\\
 &=\KL(w\|\hat p)+\log(Z^*/\hat Z).
\end{align*}
The first term vanishes only at $w=\hat p$ and is otherwise positive. Thus $\hat p$ uniquely minimizes reverse KL in this class, attaining $\log(Z^*/\hat Z)$. With selection fixed, nested refinement enlarges the feasible class. Minimum reverse KL cannot rise. Output error can rise when a split breaks cancellation (Appendix~\back{A.7}{A.7}).

\hd{Optimal splits in one round}Fix the query, selected keys and current partition. Splitting a terminal cell $r$ into two nonempty residual children $a,b$ increases the approximate normalizer by
\[
 G_r=Z_a+Z_b-Z_r\ge 0.
\]
The parent logit is the count-weighted mean of the child logits. Strict convexity of the exponential gives the inequality, with equality precisely when the means agree.

For disjoint splits $J$, the gains add. Canceling $Z^*$ gives the reverse-KL decrease
\[
 \Delta\KL(J)=\log\!\left(1+\frac{\sum_{r\in J}G_r}{\hat Z}\right).
\]
The logarithm is increasing. Among eligible distinct cells, choose the $B$ largest gains, or all if fewer qualify. This minimizes reverse KL for one round of equal-cost splits. The result does not extend to later rounds or output NMSE.

\hd{Variation resolved by a split}Put $w_s=c_s/c_r$ and $\Delta=\bar\ell_a-\bar\ell_b$. The child means differ from $\bar\ell_r$ by $w_b\Delta$ and $-w_a\Delta$. Expanding about $\Delta=0$ gives
\begin{align*}
 G_r &= Z_r\bigl(w_a e^{w_b\Delta}+w_b e^{-w_a\Delta}-1\bigr)\\
     &= \frac{Z_r}{2}\frac{c_a c_b}{c_r^2}\Delta^2
          + O\bigl(Z_r|\Delta|^3\bigr).
\end{align*}
Let $\sigma_s^2$ denote logit variance under uniform sampling of residual keys in cell $s$. The law of total variance gives
\[
 \sigma_r^2 =
 \underbrace{w_a\sigma_a^2+w_b\sigma_b^2}_{\text{within children}}
 +\underbrace{w_a w_b\Delta^2}_{\text{between children}} .
\]
To second order, the gain is half the approximate parent mass times the between-child variance. At fixed counts and child means, within-child variation leaves the exact gain unchanged. It can still affect the output.

Mass alone ranks by $Z_r$. The reported mass-times-variance runs use Eq.~\eqref{eq:priority}, a parent score based on diagonal covariance. Exact gain instead uses the proposed child means (Appendix~\hyperref[gain]{A.2}). It needs no squared-key sums and remains untested on recorded inputs.

\hd{Output error}Suppose $\|v_j\|_2\le V$ and each residual logit differs from its mean by at most $\varepsilon$. If $\alpha$ is the dense probability of the residual keys, then
\begin{equation}
 \|\hat y-y\|_2\le V\varepsilon\sqrt{\alpha}.\label{eq:bound}
\end{equation}
\textit{Proof.} Set $\delta=\ell-a$, $p(t)=\sm(a+t\delta)$ and $y(t)=\sum_j p_j(t)v_j$ for $0\le t\le1$. Differentiating gives $y'(t)=\sum_j p_j(t)(v_j-y(t))\delta_j$. By Cauchy--Schwarz,
\[
 \|y'(t)\|_2^2\le
 \mathbb E_{p(t)}\|v-y(t)\|_2^2\,\mathbb E_{p(t)}\delta^2
 \le V^2\varepsilon^2\alpha(t),
\]
where $\alpha(t)$ is the residual probability. Within a cell, $\sum_j\exp(a_j+t\delta_j)$ is convex with zero derivative at zero. Each cell's mass is nondecreasing while selected mass before normalization is constant. Thus $\alpha(t)\le\alpha(1)=\alpha$. Integrating proves the bound. \hfill$\square$

\subsection{Complexity Comparison with Existing Methods}
A fixed temporal window grows with spatial resolution (Table~\ref{t:cost}). Recursive search can visit the same candidates as flat search until the number of descendants exceeds the path budget.
\begin{table}[htb]
\tcap{t:cost}{Cost per head at fixed width}{Storage includes inputs and outputs. $w$ counts keys in a window. The final two rows use fixed search budgets and a fixed query chunk size.}
\begin{tab}{lll}
Method & Work & Storage\\\midrule
Dense, materialized & $\Theta(N^2)$ & $\Theta(N^2)$\\
FlashAttention~\src{flash}{3} & $\Theta(N^2)$ & $O(N)$\\
Sliding window & $O(Nw)$ & $O(N)$\\
Flat lists & $\Theta(N^2)$ & $O(N)$\\
Recursive search and tree & $O(N\log N)$ & $O(N)$\\
\end{tab}
\end{table}

% Section source: experiments
\sect{6}{Experiments}
We organize the experiments around five questions.
\begin{enumerate}[label=\textbf{RQ\arabic*.},leftmargin=27pt,topsep=4pt,itemsep=3pt]
\item How closely do the approximations reproduce dense attention and the resulting video?
\item How much time and memory does the hierarchy use, including construction and search?
\item How does error change with duration, and how do pair counts scale with resolution?
\item How do retrieval, geometry and adaptive refinement affect the approximation?
\item How far does the representation reach, and what does error by query time measure?
\end{enumerate}

\subsection{Experimental Setup}
\hd{Recorded inputs}We evaluate the frozen model on recordings of its projected queries, keys and values (Table~\ref{t:inputs}). For every sampled query the reference uses all 86,640 keys in its head. The exact-ranking experiment scores keys in blocks of 2,048, then retains the highest logits separately in each head. Sixteen contiguous positions in each of 48 layers across three updates and 32 heads yield 73,728 head outputs.

\begin{table}[htb]
\tcap{t:inputs}{Two-minute attention comparisons}{Counts are query positions before splitting into heads. Only the development set compares split policies on identical recorded queries.}
\begin{tab}{lrrl}
Study & Layers & Queries & Selection\\\midrule
Exact ranking &48&2,304&Exhaustive\\
Development &6&12&Learned\\
Query time &6&1,536&Learned\\
All layers &48&12,288&Balanced flat\\
\end{tab}
\end{table}

\hd{Metrics and controls}We report cosine similarity and NMSE before the output projection. We use cosine $\ge0.99$ and NMSE $\le0.02$ as descriptive thresholds. Their relation to perceived quality is unknown. Generation starts from the same prompt and noise for each method. Each run follows its own trajectory. We compare the final video latent with a dense run and compute structural similarity (SSIM) on decoded frames.

\hd{Synthetic inputs}We compare eight operators on identical grids with known block structure. Each trial uses one head of width 128, 48 queries and one of three seeds. The public PyTorch implementation runs in FP32 on one AMD EPYC 9V74 CPU thread. We time the complete operator, including index construction, and record peak process memory. Appendix~\back{D.11}{D.11} specifies the distribution and timing protocol. We report H200 measurements on recorded video separately.

\subsection{Main Results (RQ1)}
\hd{Exact retrieval}The first two rows of Figure~\ref{fig:rank} hold the 3,072 highest-scoring keys fixed. We divide the flattened sequence into 256 contiguous blocks and remove the selected keys before computing each block mean. Summarizing the rest reduces NMSE from 0.15878 to 0.00816, a factor of 19.5. Reducing the selection to 512 keys gives NMSE 0.03058 with the same number of summaries. All four rows score every key during search.
\begin{figure}[htb]
\centering
% Figure: ranking
\begin{tikzpicture}[x=1bp,y=1bp,font=\sffamily\footnotesize,inner sep=0pt,text=ink]
\path[use as bounding box] (0,0) rectangle (242,93);
\node[anchor=west,font=\sffamily\footnotesize\bfseries] at (0,87){Keys};
\node[anchor=west,font=\sffamily\footnotesize\bfseries] at (38,87){Groups};
\node[anchor=west,font=\sffamily\footnotesize\bfseries] at (81,87){Attention NMSE};
\foreach \x/\t in {81/0,119/.05,157/.10,195/.15}{
\draw[gridline] (\x,12)--(\x,79);
\node[text=slate] at (\x,5){\t};}
\foreach \y/\lab/\gr/\v/\col in {70/{3,072}/0/.15878/cold,54/{3,072}/256/.00816/pine,38/{1,536}/256/.01475/slate,22/{512}/256/.03058/slate}{
\node[anchor=east] at (25,\y){\lab};
\node[anchor=east] at (61,\y){\gr};
\fill[\col] (81,\y-5) rectangle ({81+760*\v},\y+5);
\node[anchor=east,font=\sffamily\bfseries\footnotesize,text=\col] at (241,\y){\v};}
\end{tikzpicture}
\par
\raggedright\fcap{fig:rank}{Exact ranking on two-minute video}{The first two rows differ only in how they treat the unselected keys. The last two reduce the number of individual keys and keep 256 summaries.}
\end{figure}

A second estimator draws 512 positions uniformly with replacement and uses the unselected draws to estimate the missing numerator and denominator. Its aggregate NMSE falls from 0.00816 to 0.00509 relative to centroids, while high-band NMSE rises from 0.0492 to 87.97 (Table~\ref{t:spectrum}). The spectrum follows 16 contiguous queries in flattened order and cannot identify flicker.

\begin{table}[htb]
\tcap{t:spectrum}{Error with the top 3,072 keys fixed}{The high band is the upper third of the discrete spectrum. The estimators have different budgets. Appendix~\back{B.1}{B.1} gives the estimator.}
\begin{tab}{lrr}
Residual treatment & NMSE & High band\\\midrule
Discard & .15878 & 518.01\\
256 centroids & .00816 & \textbf{.0492}\\
512 random draws & \textbf{.00509} & 87.97\\
\end{tab}
\end{table}

\hd{All 48 layers}On a separate recording we use a flat, balanced index with at most 4,080 candidates per query. We keep 512 keys and represent the other 86,128 with at most 2,304 summaries. Across 256 queries per layer, cosine similarity is 0.99338 and NMSE is 0.01138. Forty-three of 48 layers meet both criteria. Layer 0 has NMSE 0.06993.

\hd{Generation}We generate 97 frames at $640\times384$ with seed 20260804. The baseline uses a moment estimator with 2,048 cells. In layers 0--39 of the last three updates, we replace it with the adaptive tree or dense attention. The intervention affects 120 of 528 video attention calls. The approximate runs use the same learned selector with 1,536 keys per head. Their selected keys can diverge as their states evolve.

\begin{table}[htb]
\tcap{t:gen}{Generation from the same initial noise}{Each row compares a complete run with a fully dense reference. The first two metrics measure final latents. SSIM measures decoded frames.}
\begin{tab}{lrrr}
Method in 120 calls & Cosine & NMSE & SSIM\\\midrule
Moment estimate &.94328&.11261&.90788\\
Adaptive tree &.98923&.02145&.98404\\
Dense replacement &.99600&.00793&.99207\\
\end{tab}
\end{table}

Changing the rule and budget reduced final latent NMSE from 0.11261 to 0.02145 (81\%) and raised SSIM from 0.90788 to 0.98404 (Table~\ref{t:gen}). Dense replacement in the same 120 calls gave NMSE 0.00793. The other 408 calls retained the moment estimator.

\subsection{Computational Efficiency (RQ2)}
\hd{Matched CPU comparison}Table~\ref{t:cpu} includes a five-second window on each side, linear attention with positive features, mean pooling over blocks of 64 and exact top-512 selection. The last three rows use the same coarse probes. Dense attention forms 48 rows of scores. The hierarchy builds an index over 173,040 keys to answer the same queries.

\begin{table}[htb]
\tcap{t:cpu}{Four-minute synthetic grid}{NMSE pools the errors across three seeds. Seconds and peak resident memory are medians. Time includes construction.}
\begin{tab}{lrrr}
Operator & NMSE & Sec. & MiB\\\midrule
Dense & 0 & .100 &647\\
Local window &40.957&.042&647\\
Linear attention &.807&.175&648\\
Block pooling &.781&.017&647\\
Exact top-512 &52.913&.100&647\\
Retrieved keys only &50.858&4.962&1,541\\
Tree, 4 paths &.148&5.574&1,541\\
Tree, 16 paths &.226&6.143&1,541\\
\end{tab}
\end{table}

For 48 queries the four-path tree took 5.574 s against 0.100 s for dense attention, with higher peak memory. Construction took 4.38 s. A full layer would amortize that cost differently. The GB10 FlashAttention comparison in Appendix~\hyperref[D.4]{D.4} uses a separate learned operator.

The four-path tree has the lowest error among the approximations in Table~\ref{t:cpu}. Pooling 2,704 contiguous blocks is fastest. Two additional controls use 1,820 tiles. Aligning them with the known synthetic boundaries gives NMSE 0.04765. Shifting them gives 0.73486, versus 0.14777 for the four-path tree. Small dense output energies can make NMSE exceed one.

\hd{GPU timings}On 512 queries, fusing correction and reduction cuts refinement kernel time by a factor of 3.24 and lowers peak allocation by 6.11 GiB (Table~\ref{t:gpu}). These measurements exclude fitting the index. In a separate comparison, changing the tile shape for selected-key subtraction reduces one full update from 668.875 to 646.235 seconds. Both implementations produce the same latent bit for bit.

A full attention evaluation at layer 32 with 86,640 queries took about 75 seconds in 339 chunks, including compilation and tree construction. Peak device use was about 65.5 GiB (Appendix~\back{D.2}{D.2}).

\begin{table}[htb]
\tcap{t:gpu}{Refinement kernel on an H200}{The same 512 queries attend to 86,640 keys in chunks of 128. Peak allocation is measured on the GPU. Both rows implement the hierarchy.}
\begin{tab}{lrr}
Implementation & Time (ms) & Peak (GiB)\\\midrule
Separate operations &809.9&20.88\\
Fused reduction &250.2&14.77\\
\end{tab}
\end{table}

\hd{Arithmetic}Counting a multiply and an add as two operations, dense score and value products require approximately $4N^2d$ FLOPs per head, or 0.97 and 3.84 trillion at one and two minutes. The corresponding maximum final sums contain 6.48\% and 3.25\% as many terms as dense attention. Total FLOPs including construction, search, intermediate scores and corrections were not measured.

\subsection{Scalability Analysis (RQ3)}
A single subdivision suffices through $512\times4\times64=131{,}072$ keys. At one and two minutes the search retains every child of each probed list. Only the four-minute synthetic grid tests pruning within lists. A list of up to 338 keys now requires a second subdivision. Each of the sixteen resulting leaves holds at most 22 keys. Retaining four leaves per probed list bounds the padded width at $2\times12\times4\times22=2{,}112$ slots.

\begin{table}[htb]
\tcap{t:length}{Duration at fixed search and refinement budgets}{The grid has $12\times20$ positions per latent time. Overlap compares against all descendants of the same probed lists. It does not measure exhaustive recall.}
\begin{tab}{rrrrrr}
Sec. & Keys & Overlap & CPU s & MiB & NMSE\\\midrule
60 &43,440&100\%&1.951&627&.04162\\
120 &86,640&100\%&5.337&920&.11347\\
240 &173,040&62.7\%&5.574&1,541&.14777\\
\end{tab}
\end{table}

NMSE rises by 0.07185 before pruning and by 0.03430 at the next duration (Table~\ref{t:length}). Inputs and retrieval change with length, so the sweep cannot isolate the cause. At four minutes, retaining all sixteen paths increases the padded candidate count from 2,112 to 8,448 and raises NMSE from 0.148 to 0.226. A wider search also changes which keys remain together in a summary.

\hd{Spatial resolution}At one minute the model processes 10,860 tokens on the $6\times10$ grid and 43,440 on the $12\times20$ grid. This quadruples the number of tokens and multiplies the dense pair count by sixteen. The denoising step also changes, so these runs cannot isolate the effect of resolution on time or accuracy.

\subsection{Ablation Studies (RQ4)}
\hd{Geometry}We hold the selected keys and moment estimator fixed and group the remaining keys into 2,048 contiguous blocks or a $128\times4\times4$ grid. The grid reduces NMSE at every tested selection budget (Table~\ref{t:geometry}).

In a separate 97-frame generation with 444 selected keys and 2,048 cells, changing only the layout from contiguous blocks to a 3-D grid lowered latent NMSE from 0.43273 to 0.37501 (13.34\%). SSIM rose from 0.66128 to 0.71228. The two runs took 548.36 and 550.05 s, a 0.31\% difference. This comparison isolates geometry. Table~\ref{t:gen} changes both the rule and the budget.

\begin{table}[htb]
\tcap{t:geometry}{Changing only the partition}{Sixteen queries in each of twelve layers share the same selected keys between methods.}
\begin{tab}{rrrr}
Keys & Flat & Video grid & Reduction\\\midrule
256&.02063&.01369&33.7\%\\
512&.01506&.01016&32.5\%\\
1,536&.00837&.00612&26.9\%\\
\end{tab}
\end{table}

\hd{Refinement}We use two development queries in each of six layers. A learned selector holds 1,536 indices fixed per query. At a cap of 5,632 terms, NMSE falls from 0.04807 for uniform subdivision to 0.01603 for mass alone and 0.01425 for mass times variance (Table~\ref{t:split}). Ranking by mass accounts for 94.7\% of the absolute decrease from uniform to the combined rule. Adding the variance term in Eq.~\eqref{eq:priority} reduces the mass-only error by 11.1\%. The larger panels each test one policy. The public refinement CSV omits the 5,632-term mass-only row, limiting independent verification.

For the six-layer evaluation we chose the 3,840-term policy. It used 2,300.2 of 2,304 summaries on average during development.

\begin{table}[htb]
\tcap{t:split}{Refinement on twelve development queries}{Width caps individual terms plus terminal cells. Adaptive depth is at most 16. $B$ limits the splits at each depth.}
\begin{tab}{lrrr}
Rule & Width & Cosine & NMSE\\\midrule
Uniform depth 12&5,632&.98157&.04807\\
Uniform depth 14&17,920&.98975&.02757\\
Uniform depth 16&59,824&.99719&.01042\\
Mass, $B=256$&3,840&.99072&.01906\\
Mass, $B=512$&5,632&.99298&.01603\\
Mass $\times$ var., $B=128$&2,816&.99035&.02037\\
Mass $\times$ var., $B=256$&3,840&.99250&.01641\\
Mass $\times$ var., $B=512$&5,632&.99409&.01425\\
\end{tab}
\end{table}

On the two-minute grid, increasing $\sigma$ reduces both within-block key similarity and query--key correlation. The advantage of adaptive refinement shrinks (Table~\ref{t:noise}). At $\sigma=0.5$ uniform and adaptive evaluation take 1.03 and 2.56 seconds, respectively, including exact retrieval. Their peak process memory is 619 and 814 MiB. Equal final width leaves the cost of intermediate cells unconstrained.

\begin{table}[htb]
\tcap{t:noise}{Synthetic noise at equal maximum width}{Both rules use the same exact top 1,536 keys and at most 5,632 terms. Each row pools 144 queries.}
\begin{tab}{rrrr}
$\sigma$&Uniform&Adaptive&Error reduction\\\midrule
0.2&.03771&.03431&9.02\%\\
0.5&.05644&.05625&0.35\%\\
0.8&.06119&.06252&$-2.18$\%\\
\end{tab}
\end{table}

\subsection{Temporal Reach and Evidence (RQ5)}
Of at least 43,200 keys across the minute boundary, at most $89\times240$ are less than 30 seconds away. With 3,072 individual selections, at least 18,768 keys across that boundary and 30 seconds or more away enter through summaries. Their attention mass has no positive uniform lower bound.

\begin{figure}[htb]
\centering
% Figure: time
\begin{tikzpicture}[x=1bp,y=1bp,font=\sffamily\footnotesize,inner sep=0pt,text=ink]
\path[use as bounding box] (0,0) rectangle (242,103);
\node[anchor=west,font=\sffamily\footnotesize\bfseries] at (0,98){Attention NMSE};
\node[anchor=east,text=slate] at (241,98){Query time (s)};
\foreach \y/\v in {16/0,48/.01,80/.02}{
\draw[gridline](23,\y)--(239,\y);
\node[anchor=east] at (19,\y){\v};}
\foreach \n/\v in {0/.0162,1/.0162,2/.0160,3/.0171,4/.0200,5/.0170,6/.0145,7/.0146,8/.0149,9/.0164,10/.0187,11/.0193}{
\ifnum\n<6\def\bc{cold}\else\def\bc{pine}\fi
\fill[\bc] ({24+\n*18},16) rectangle ({40+\n*18},{16+3200*\v});}
\foreach \n/\x in {0/0,2/20,4/40,6/60,8/80,10/100,12/120}{\node at ({23+18*\n},7){\x};}
\draw[slate,dashed] (23,80)--(239,80);
\node[anchor=east,text=slate] at (237,86){Reference criterion};
\end{tikzpicture}
\par
\raggedright\fcap{fig:time}{Full-context attention NMSE by query time}{Each bar covers ten seconds. The 1,536 sampled queries come from six layers. Every query attends to all 86,640 keys.}
\end{figure}
Figure~\ref{fig:time} bins by query time. A query at 65 s stays in the same bin whether it matches a key at 5 or 64 s. Error by separation remains unknown. The six-layer panel gives NMSE 0.01674. Eleven of twelve bins pass, with NMSE 0.020001214 at 40--50 s. All twelve bins in the separate 48-layer panel meet both criteria (NMSE 0.00995--0.01244).

\medskip\noindent\begin{minipage}{\linewidth}
\tcap{t:scope}{Fraction of keys scored individually in the final sum}{Full resolution. The short run uses a learned selector and the longer cases use a content index.}
\begin{tab}{lrrr}
Setting & Keys & Individual & Fraction\\\midrule
97-frame generation &3,120&1,536&49.2\%\\
60 s generation &43,440&512&1.18\%\\
120 s recording &86,640&512&0.59\%\\
\end{tab}
\end{minipage}\par\medskip
\hd{One-minute generation}We generated 1,441 frames of a lighthouse keeper walking along a cliff. The recursive configuration retained all 181 latent times at each update, with 512 individual keys and 42,928 summarized keys at full resolution (Table~\ref{t:scope}). The $640\times384$ run took 6,229 s on one H200 with seed 20260810, audio off and dense fallback disabled in the configuration. Without a per-call trace or matched dense video, this run establishes feasibility (Appendix~\hyperref[D.10]{D.10}).

% Section source: discussion
\sect{7}{Discussion and Limitations}
An exact ranking maximizes the retained mass at a given budget. Whether that mass suffices depends on the values outside the selected set. If $s$ and $u$ denote the dense conditional means of selected and unselected values and $\alpha$ is the residual probability, the error from keeping only the selected values is $\alpha(s-u)$. Summaries estimate both $\alpha$ and $u$.

A better fit to the attention distribution need not improve the output. In Appendix~\hyperref[A.7]{A.7}, splitting one cell reduces reverse KL yet raises absolute output error from zero to 0.151 by breaking a cancellation. Likewise the aggregate and high-band errors in Table~\ref{t:spectrum} rank the two residual estimators differently.

At 97 frames with 2,048 centroid summaries, doubling the selection from 222 to 444 keys increased final latent NMSE from 0.27996 to 0.37789 (Table~\ref{app19}). Each additional key changes its former group's count and mean.

At a selection fraction near 7.1\%, doubling summaries from 1,024 to 2,048 reduced latent NMSE from 0.28184 to 0.27996 at 97 frames and from 0.41252 to 0.10582 at 241 frames. Both comparisons use one prompt and seed.

\hd{Scope of the evidence}Only twelve development queries compare policies on matched recorded inputs. The larger panels cannot establish whether variance helps across layers. The records do not establish whether development, training and evaluation queries overlap (Appendix~\hyperref[B.11]{B.11}). No measurements compare the exact gain rule with the parent score.

The hierarchy was slower than dense attention on the sampled CPU workload. The 3.24-fold kernel gain measures only one part of the computation. Matched GPU and end-to-end comparisons against optimized dense and compensated attention remain unavailable. Only the four-minute case in the synthetic duration sweep exercises descendant pruning. Private LTX-2.3 inputs limit reproduction. Appendices~\hyperref[D.6]{D.6} and~\hyperref[E]{E} time different operators.

\sect{8}{Conclusion}
On two-minute inputs, summarizing the keys outside the top 3,072 reduced full-context attention NMSE by a factor of 19.5 with the ranking held fixed. The hierarchy lets each query retrieve individual matches anywhere in the shot and represent the rest at different resolutions. With balanced flat retrieval it achieved NMSE 0.01138 across 48 layers on a separate recording.

For a fixed partition the centroid weights minimize reverse KL within the class of distributions uniform in each cell. This gives an exact rule for choosing one round of equal-cost splits. Its effect on output error remains an empirical question.

The $O(N\log N)$ bound assumes balanced construction, fixed head width and fixed budgets. At fixed budgets, synthetic NMSE rose from 0.0416 to 0.1478 as duration grew from one to four minutes. Coverage alone cannot ensure fidelity. A useful next step is to ask when variation in values warrants a finer partition. In the exhaustive comparison, allocating 256 terms to the residual let 512 individual keys reproduce the dense output more closely than 3,072 individual keys alone.

\onecolumn

% Section source: bib
\fancyhead[C]{{\small\bfseries Beyond Top-K: Adaptive Spatiotemporal Summaries for Long-Video Attention}\\[-1pt]
{\fontsize{7.5}{9}\selectfont\back{s:1}{\textcolor{black}{Main paper}}\sep\back{s:8}{\textcolor{black}{Conclusion}}\sep\back{refs}{\textcolor{black}{References}}\sep\back{appendix-start}{\textcolor{black}{Appendix}}\sep\back{A}{\textcolor{black}{A Algorithms}}\sep\back{B}{\textcolor{black}{B Ablations}}\sep\back{C}{\textcolor{black}{C Learning}}\sep\back{D}{\textcolor{black}{D Systems}}\sep\back{E}{\textcolor{black}{E Motion}}}}
\phantomsection\label{refs}\addcontentsline{toc}{section}{References}
\section*{References}
\begin{enumerate}[label={[\arabic*]},leftmargin=24pt,itemsep=7pt]
\item\label{bib1} A. Vaswani et al. Attention is all you need. NeurIPS, 2017. \href{https://arxiv.org/abs/1706.03762}{arXiv:1706.03762}.
\item\label{bib2} Y. HaCohen et al. LTX-2: Efficient joint audio-visual foundation model. \href{https://arxiv.org/abs/2601.03233}{arXiv:2601.03233}, 2026.
\item\label{bib3} T. Dao, D. Y. Fu, S. Ermon, A. Rudra and C. Ré. FlashAttention: Fast and memory-efficient exact attention with IO-awareness. NeurIPS, 2022. \href{https://arxiv.org/abs/2205.14135}{arXiv:2205.14135}.
\item\label{bib4} P. Zhang et al. Fast video generation with sliding tile attention. ICML, 2025. \href{https://arxiv.org/abs/2502.04507}{arXiv:2502.04507}.
\item\label{bib5} A. Roy, M. Saffar, A. Vaswani and D. Grangier. Efficient content-based sparse attention with Routing Transformers. \href{https://arxiv.org/abs/2003.05997}{arXiv:2003.05997}, 2020.
\item\label{bib6} E. Lu et al. MoBA: Mixture of block attention for long-context LLMs. \href{https://arxiv.org/abs/2502.13189}{arXiv:2502.13189}, 2025.
\item\label{bib7} J. Yuan et al. Native sparse attention: Hardware-aligned and natively trainable sparse attention. \href{https://arxiv.org/abs/2502.11089}{arXiv:2502.11089}, 2025.
\item\label{bib8} F. Locatello et al. Object-centric learning with Slot Attention. \href{https://arxiv.org/abs/2006.15055}{arXiv:2006.15055}, 2020.
\item\label{bib9} Z. Xiao et al. Trajectory attention for fine-grained video motion control. \href{https://arxiv.org/abs/2411.19324}{arXiv:2411.19324}, 2024.
\item\label{bib10} T. M. Nguyen, V. Suliafu, S. J. Osher, L. Chen and B. Wang. FMMformer: Efficient and flexible transformer via decomposed near-field and far-field attention. \href{https://arxiv.org/abs/2108.02347}{arXiv:2108.02347}, 2021.
\item\label{bib11} Y. Kang, G. Tran and H. De Sterck. Fast multipole attention: A scalable multilevel attention mechanism for text and images. \href{https://arxiv.org/abs/2310.11960}{arXiv:2310.11960}, v4, 2025.
\item\label{bib12} X. Zhou et al. SVG-EAR: Parameter-free linear compensation for sparse video generation via error-aware routing. \href{https://arxiv.org/abs/2603.08982}{arXiv:2603.08982}, 2026.
\item\label{bib13} S. Han et al. Veda: Scalable video diffusion via distilled sparse attention. \href{https://arxiv.org/abs/2605.30325}{arXiv:2605.30325}, 2026.
\item\label{bib14} K. Grauman et al. Ego4D: Around the world in 3,000 hours of egocentric video. \href{https://arxiv.org/abs/2110.07058}{arXiv:2110.07058}, 2021.
\item\label{bib15} M. Oquab et al. DINOv2: Learning robust visual features without supervision. \href{https://arxiv.org/abs/2304.07193}{arXiv:2304.07193}, 2023.
\item\label{bib16} Z. Huang et al. Every query routes itself: Accelerating video diffusion transformers with per-query routed sparse attention. \href{https://arxiv.org/abs/2611.24479}{arXiv:2611.24479}, 2026.
\item\label{bib17} Y. Li et al. DecoupAttn: Decoupled sparse attention for training-free acceleration of video diffusion. \href{https://arxiv.org/abs/2611.05917}{arXiv:2611.05917}, 2026.
\item\label{bib18} A. Katharopoulos, A. Vyas, N. Pappas and F. Fleuret. Transformers are RNNs: Fast autoregressive transformers with linear attention. ICML, 2020. PMLR 119.
\item\label{bib19} E. Liu, Y. Wang, C. Zhou, Y. Wang and C. Xu. GlanceAttn: Glance-compensated sparse attention for fast and accurate video diffusion. \href{https://arxiv.org/abs/2612.08952}{arXiv:2612.08952}, 2026.
\end{enumerate}

\twocolumn
\raggedbottom\mathskip

% Section source: A
\appendix
\newcommand{\asec}[2]{\section{#2}\label{#1}}
\newcommand{\ass}[2]{\subsection{#2}\label{#1}}
\newenvironment{atab}[4]{\begin{table}[htb]\tcap{app#1}{#2}{#3}\begin{tab}{#4}}{\end{tab}\end{table}}
\newcommand{\studydata}[2]{\href{https://github.com/oramada/subquadratic-video-attention/blob/main/results/#1.csv}{#2}}
\phantomsection\label{appendix-start}\pdfbookmark[0]{Appendix}{appstart}
{\sffamily\bfseries\LARGE\color{ink}Appendix\par}
\asec{A}{Algorithms and Invariants}
Throughout the appendix $n=N=THW$ is the number of video tokens. We suppress query and head indices when the argument concerns a single attention distribution.

\ass{A.1}{A bound on distinct candidates}
Two lists from different tables may contain exactly the same keys. An upper bound on list size limits work, but a guarantee of $K$ distinct candidates requires a lower bound as well.

The primary table partitions $n$ keys into $P$ lists. Set $m=\lfloor n/P\rfloor>0$. If each list holds at least $m$ keys and all descendants survive, probing $p$ distinct primary lists yields at least $pm$ distinct positions. For a minimum probe count $p_0$, choose
\[
 p=\max\{p_0,\lceil K/m\rceil\},\qquad p\le P .
\]
For $p_0=12$, $K=P=512$ and 181 latent times, the two one-minute grids give the following bounds.
\begin{center}
\begin{tab}{lrrrr}
Grid & Keys & $m$ & $p$ & Minimum $pm$\\\midrule
$6\times10$ &10,860&21&25&525\\
$12\times20$ &43,440&84&12&1,008\\
\end{tab}
\end{center}
Balancing transfers keys from overfull lists to deficient ones by minimum assignment penalty. This matters even for identical keys, where a tie could direct all assignments to the same list. After descendant pruning, the quota no longer suffices. The public selector checks distinct valid indices after merging and before reranking. The archived generation configuration does not record these counts for each call.

\ass{A.2}{Implementation and split selection}
\hd{Stable reduction}For a nonempty group of terms with logits $x_j$ and values $v_j$, use a triple
\[
 (m,z,v)=\left(\max_j x_j,\sum_j e^{x_j-m},
                   \sum_j e^{x_j-m}v_j\right).
\]
For a summary, $x_j$ includes the log count. Merge two nonempty triples at $m'=\max(m_1,m_2)$ by
\[
 (z',v')=\sum_{j=1}^2 e^{m_j-m'}(z_j,v_j).
\]
An empty group adds zero mass and numerator. Skip it before taking a maximum or logarithm. With at least one key and finite logits the final denominator is positive, so the output is $v'/z'$.

\begin{figure}[htb]
\noindent\textcolor{pine}{\rule{\linewidth}{.8pt}}\par
\noindent\textbf{Algorithm 1. Parent mass times variance}\par
\smallskip{\small
\noindent\textit{Precompute per head.} Build the balanced index and the sums of keys, squared keys and values on the shared tree. For each query proceed as follows.
\begin{enumerate}[leftmargin=15pt,itemsep=3pt]
\item Probe both tables, traverse the surviving paths and deduplicate valid leaf indices. Raise an error in the reference implementation if fewer than $K$ remain.
\item Rank by the original logits. Initialize the reduction with the top $K$. Record their contributions along their ancestor paths and start at depth $d_0$.
\item Subtract stored selected contributions from each active cell.
\item Omit empty cells. Compute residual means, mass and weighted values. Finalize singletons and all cells at depth $D$.
\item Rank the remaining parents by Eq.~\eqref{eq:priority}. Split at most $B$ and finalize all others. Repeat steps 3--5 on the children.
\item Merge every terminal term once with the selected terms and divide weighted value by mass.
\end{enumerate}}
\noindent\textcolor{pine}{\rule{\linewidth}{.5pt}}
\end{figure}

The reference parent rule excludes counts below two before ranking. A chosen parent can still have one empty child. The implementation masks that child and specifies no stable tie order for equal priorities. It forms value means before choosing splits. Appendix~\hyperref[D.8]{D.8} describes a separate optimization that defers this work.

\phantomsection\label{gain}
\hd{One-round reverse-KL gain}Fix the selection and consider four residual logits $(-1,-1,+1,+1)$. Both partitions below start with mean zero, variance one and approximate mass $Z_r=4$.
\begin{center}
\begin{tab}{lrrr}
Cut & Child $a$ & Child $b$ & $G_r$\\\midrule
Mixed & $(-1,+1)$ & $(-1,+1)$ & $0$\\
Separated & $(-1,-1)$ & $(+1,+1)$ & $2/e+2e-4$\\
\end{tab}
\end{center}
The mixed cut leaves all variance inside the children. The separated cut resolves between-child variance $\tfrac14(-1-1)^2=1$ and recovers the full missing mass. The quadratic prediction in Section~5.3 is $4/2=2$, compared with an exact gain of $2.1723$. The reverse-KL reduction is $\log(1+2.1723/\hat Z)$ to the same precision, with $\hat Z$ including all terms before the split. Even a perfect estimate of parent variance assigns both cuts the same priority.

\hd{One round with selection fixed}Begin with the residual terminal cells. Compute prospective child counts and key sums after subtraction. Consider only cuts with two nonempty children. Evaluate their mean logits, rank the cuts by $G_r$ and retain up to $B$ largest gains, breaking ties in tree order. Replace those parents, compute the terminal value means and normalize jointly with individual keys. Testing prospective children adds work even when most proposals are rejected. We have no recorded-input comparison of this rule with Algorithm~1.

\hd{Numerical evaluation}Use a common shift for a query or restore all gains to a common scale before ranking. For $u_s=\bar\ell_s-\bar\ell_r$, the identity $\sum_s c_s u_s=0$ gives
\[
 G_r=e^{\bar\ell_r}\sum_{s\in\{a,b\}}c_s
 \bigl(\operatorname{expm1}(u_s)-u_s\bigr).
\]
For very small $u$, the subtraction itself loses precision. Use $u^2/2+u^3/6+O(u^4)$ locally.

\ass{A.3}{An exact check on the residual}
Two equal logits $\ell$ with values 2 and 4 give one summary of weight $2e^\ell$ and value 3. Selecting the first key leaves a singleton with value 4 alongside the individual value 2. The output remains 3. Omitting subtraction counts the first key twice and gives $8/3$.

\ass{A.4}{Accounting for every key}
\hd{Proposition 1}For any selection $S$, the individual terms and terminal residual sets partition the keys. Complete refinement recovers dense attention in exact arithmetic.

\textit{Proof.} The initial regions cover the grid disjointly. Removing $S$ leaves disjoint residual sets. A split preserves their union and disjointness. At a singleton, Eq.~\eqref{eq:mass} gives both the true numerator and mass. The claim follows by induction.\hfill$\square$

\hd{Size of the frontier}At depth $j$ at most $\min(B,2^j)$ parents split. A split adds at most one nonempty terminal cell, so
\begin{equation}
 |\mathcal L|\le 2^{d_0}+\sum_{j=d_0}^{D-1}\min(B,2^j).
\end{equation}
With $d_0=6$, $D=16$ and $B=256$, the first two levels allow 64 and 128 splits, followed by eight levels of at most 256. The resulting 2,240 splits visit up to 4,544 cells and leave at most 2,304 summaries. Adding 1,536 individual terms gives a final width of at most 3,840.

\hd{Query-specific statistics}The tuple $M_r$ in Section~4.4 adds across disjoint children. Subtract the tuple for $S\cap T_r$ at each visited node. Each selected key changes only one path, so $O(KD)$ vector additions suffice per query. The tree geometry can remain fixed even when two queries have different residual means in every region.

\ass{A.5}{A numerical example of refinement}
Let $q=1$ in one dimension. A selected key with logit 2 and value 1 contributes $e^2$ to both sums. Four residual keys have logits $(-1,-1,1,1)$ and values $(0,0,2,2)$. Their common summary has mean logit zero and mean value one. The unsplit output is exactly $(e^2+4)/(e^2+4)=1$.
\begin{atab}{13}{A single split}{Both alternatives include the individual key. The counts refer to original positions.}{llrrr}
Stage & Term & Keys & Mass & Numerator\\\midrule
Before & Selected &1&$e^2$&$e^2$\\
 & Parent &4&4&4\\\midrule
After & Selected &1&$e^2$&$e^2$\\
 & Child 1 &2&$2/e$&0\\
 & Child 2 &2&$2e$&$4e$\\
\end{atab}
Splitting after the second residual key gives
\[
 \hat y=(e^2+4e)/(e^2+2/e+2e)\simeq1.347.
\]
This equals the dense output because each child has constant logits. Pairing one key of each kind in both children leaves the output at one.

\ass{A.6}{Attention mass in long sequences}
Suppose identifying information appears in just a few frames. How much mass can these observations receive as the shot grows?

\hd{Proposition 2}Let $T'$ be a set of $m$ out of $n$ keys. If all unnormalized weights belong to $[a,b]$ with $a>0$, their total probability on $T'$ satisfies
\begin{equation}\label{eq:dilute}
 \pi(T')\le\frac{m\gamma}{m\gamma+n-m},\qquad \gamma=b/a .
\end{equation}
The set contributes at most $mb$ and its complement at least $(n-m)a$. Both extrema can hold simultaneously, proving sharpness. Attaining half the mass requires $\gamma\ge(n-m)/m$. For 16 keys out of 86,640 this requires a logit span of at least $\log 5{,}414\simeq8.60$. This necessary condition does not predict the learned scores. Summaries still estimate the mass of unselected keys, so a rare observation can remain diluted.
\begin{figure}[htb]\centering
\includegraphics[width=\linewidth]{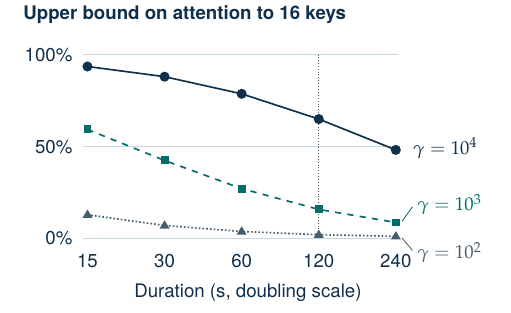}\par
\raggedright\fcap{chart6}{Dilution as a clip grows}{Equation~\eqref{eq:dilute} uses $n=240(3s+1)$ for $s$ seconds. At 120 seconds the bounds for 16 keys are 64.9\%, 15.6\% and 1.8\% for ratios 10,000, 1,000 and 100.}
\end{figure}

\ass{A.7}{Decomposition of approximation error}
Let $s,u$ be the conditional means of selected and residual values, with both sets nonempty. For residual probability $\alpha$, $y=(1-\alpha)s+\alpha u$. Keeping the selected terms exact gives
\begin{equation}
 \hat y-y=(\hat\alpha-\alpha)(u-s)+\hat\alpha(\hat u-u).
\end{equation}
The first term measures misallocated mass and the second measures error in the residual mean. For $s=1$, $u=0.8$, $\alpha=0.5$, the target is 0.9. Selection alone errs by 0.1. Restoring the denominator but setting the residual value to zero gives 0.5 and quadruples absolute error.

For centered logits $\delta_j=\ell_j-\bar\ell_r$, convexity yields
\begin{equation}
 Z_r^*/Z_r=c_r^{-1}\sum_{j\in U_r}\exp(\delta_j)\ge1.
\end{equation}
The first correction is half the within-cell logit variance. For bounded values and small deviations the conditional value has a first-order correction,
\begin{equation}
 u_r^*-\bar v_r=c_r^{-1}\sum_{j\in U_r}\delta_j(v_j-\bar v_r)
 +O(\|\delta\|_\infty^2).
\end{equation}
The diagonal proxy in Section~4.3 omits cross-coordinate covariance and does not estimate this value correction.

\hd{Counterexample}With logits $(-1,-1,0)$ and values $(-1,1,0)$, both dense attention and one summary return zero. Isolating the first key and grouping the other two yields approximately 0.151. Reverse KL falls from 0.1195 to 0.0934 by Section~5.3, yet the split breaks the cancellation between the first two values.

% Section source: B
\asec{B}{Additional Ablations}
\ass{B.1}{Exact selection and residual estimation}
For each of three full-resolution passes, 48 layers and 32 heads, the H200 experiment ranks 86,640 keys in blocks of 2,048 for 16 contiguous queries. This yields 73,728 head outputs. The first query for layer $l$ and pass $p$ is at offset
\[
 (104729l+13007p)\bmod 86625 .
\]
Only the exact-ranking study uses this sampling prescription. Each comparison holds the attention inputs fixed. We pool squared errors and dense target energies separately, including within each time bin in Figure~\ref{fig:time}. The spectrum divides real Fourier coefficients along the 16 flattened query positions into thirds by frequency index. The archive does not specify the exact bin boundaries, treatment of DC, averaging over other axes or safeguards for near-zero spectral energy. These details limit interpretation of high-band ratios.

\begin{atab}{14}{How unselected keys affect attention}{Centroids use 256 disjoint residual blocks. High band gives NMSE in the upper frequency third.}{lrrrr}
Operator & $K$ & Cosine & NMSE & High band\\\midrule
Frozen baseline &---&.97078&.05988&.3931\\
Centroids &512&.98632&.03058&.1440\\
Centroids &1,536&.99322&.01475&.0744\\
Centroids &3,072&.99619&.00816&.0492\\
Sampled residual &3,072&.99752&.00509&87.97\\
Selected only &3,072&.95454&.15878&518.01\\
Shared selection &3,072&.93072&.19473&547.00\\
Random selection &3,072&.93410&.14496&17.22\\
\end{atab}
Removing the selected indices from each block and combining its remaining means and count with the individual terms reduces NMSE by $19.5\times$ at fixed $K=3{,}072$. With $K=512$ and the same number of summaries the reduction relative to 3,072 keys alone is $5.2\times$.

The \studydata{oracle}{released results} identify shared selection by mean probability. The mask construction, sharing across queries, normalization, random draw assignments and frozen baseline settings are incompletely documented. Random selection has lower NMSE than top-3,072 alone (0.14496 versus 0.15878) and lower cosine (0.93410 versus 0.95454). This comparison changes the selected set. Residual sampling holds it fixed.

\hd{Residual sampling}Draw $M=512$ positions $J_m$ uniformly with replacement from the full sequence. Estimate the residual numerator by
\begin{equation}
 \widehat N_U=\frac{n}{M}\sum_{m=1}^M
 \mathbf{1}_{J_m\notin S}\,e^{\ell_{J_m}}v_{J_m}.
\end{equation}
Replacing each value by one gives the corresponding mass. Both sums are unbiased conditional on $S$. After adding the selected contributions, the ratio can be biased. Random sampling and centroids use different budgets. The ranking by aggregate error reverses in the high band, where weak reference energy can magnify relative errors.

\ass{B.2}{Effect of sequence length}
We generate at three lengths with the same prompt and seed 20260804 for each candidate and its length-specific dense control. The candidate recomputes exhaustive per-head rankings and 256 residual centroids at each step. For $n_L$ positions it selects approximately 3.55\%,
\begin{equation}
 K_L=\operatorname{round}\left(n_L\,\frac{3072}{86640}\right).
\end{equation}
\begin{atab}{15}{Duration sweep}{Cosine and NMSE compare final latents. SSIM compares decoded frames against the dense control at each duration. See \studydata{ladder}{ladder.csv}.}{rrrrrr}
Frames & Tokens & $K_L$ & Cosine & NMSE & SSIM\\\midrule
97&3,120&111&.6831&.6466&.4603\\
241&7,440&264&.5965&.7912&.6534\\
481&14,640&519&.5751&.8497&.6365\\
\end{atab}
The mean residual count rises from about 12 to 55 keys per block. From 97 to 241 frames latent NMSE rises from 0.6466 to 0.7912, while decoded SSIM improves from 0.4603 to 0.6534. Different reference videos and different metrics preclude interpreting either trend as the isolated effect of duration.

The recorded times are 86.09, approximately 270 and approximately 890 s, versus 35, 37 and 41 s for the dense controls. The timing boundaries are unavailable. These totals cannot isolate search cost. With all keys selected and the original attention implementation the 97-frame final state matched the dense reference bit for bit. Changes in reduction order can affect later selections.

\hd{Two records at one budget}The \studydata{ladder}{duration sweep} gives cosine 0.683058, NMSE 0.646604 and SSIM 0.460288 at 97 frames, $K=111$, $R=256$. The \studydata{support}{budget sweep} in Table~\ref{app19} gives 0.683271, 0.645879 and 0.461837 at 87.30 s. Rounding cannot explain the differences. Missing run identifiers and timer records prevent us from establishing whether the two entries share a launch, reference trajectory or timing interval. We report them separately.

\ass{B.3}{Spatial and temporal partitioning}
For a zero-based index $j$, contiguous grouping assigns block $\lfloor jR/n\rfloor$. At row boundaries adjacent indices can lie on opposite sides of an image. A block can also span a frame boundary. Instead we assign a zero-based position $(t,y,x)$ to
\begin{equation}
 \left(\left\lfloor\frac{tR_t}{T}\right\rfloor,
 \left\lfloor\frac{yR_y}{H}\right\rfloor,
 \left\lfloor\frac{xR_x}{W}\right\rfloor\right).
\end{equation}
The $361\times12\times20$ field uses $128\times4\times4$ cells. We seek high utilization subject to $R_tR_yR_x\le R$ and similar bin rates on the three axes. The archive gives no general tie objective for other grid shapes. Both layouts subtract identical selected indices and use the same moment estimator.
\begin{atab}{16}{Changing only the partition}{Sixteen stratified queries per layer in twelve layers of two-minute activations. The grid has 2,048 cells.}{rrrrr}
&\multicolumn{2}{c}{Cosine}&\multicolumn{2}{c}{NMSE}\\
$K$ & Flat & 3-D & Flat & 3-D\\\midrule
256&.98974&.99322&.02063&.01369\\
512&.99252&.99497&.01506&.01016\\
1,536&.99584&.99697&.00837&.00612\\
\end{atab}
Relative error falls by 33.7\% at 256 keys and 26.9\% at 1,536 keys. A separate partition uses $2\times2$ cells at each of 361 latent times, totaling 1,444. This is one choice within the budget. At $K=512$ it gives NMSE 0.01409. Both the spatial resolution and number of cells differ from the balanced grid. The 97-frame layout comparison in Section~6.5 also uses moments.

\ass{B.4}{Allocation of the attention budget}
Figure~\ref{chart7} varies individual keys and residual cells independently with ordinary centroids. The absolute errors therefore differ from those of the moment estimator at the same budget.
\begin{figure}[htb]\centering
\includegraphics[width=\linewidth]{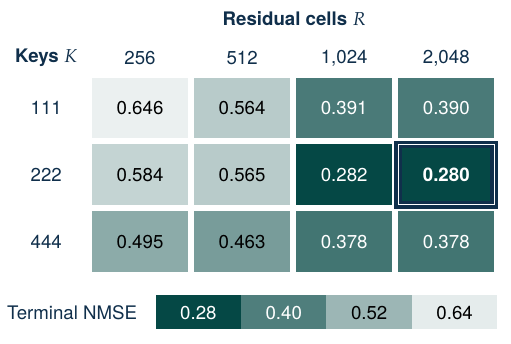}\par
\raggedright\fcap{chart7}{Centroid summaries across selection and cell budgets}{Final latent NMSE at 97 frames. The outline marks the smallest error in the tested grid. At both fine resolutions, 222 individual keys outperform 444.}
\end{figure}
At $K=222$, increasing the cell count from 512 to 1,024 roughly halves latent NMSE. Doubling it again reduces NMSE by only 0.00188. At $R=1{,}024$, moving from 222 to 444 keys raises NMSE by about 0.0964. Moving keys out of the summaries also changes the counts and means used in subsequent updates.

At 241 frames a similar selection fraction gives $K=529$. Doubling the cells from 1,024 to 2,048 reduces latent NMSE by a factor of 3.90, from 0.41252 to 0.10582. The recorded time rises from 420.02 to 528.93 s, an increase of 108.91 s.

\hd{Increasing the uniform grid resolution}On two-minute inputs, holding $K=512$ and increasing the 3-D moment budget from 2,048 to 4,096 to 8,192 reduces attention NMSE from 0.01016 to 0.00860 to 0.00738. Layer 0 still gives 0.05653. A finer uniform grid adds resolution everywhere. The policy in Section~4.3 chooses regions by query. Appendix~\hyperref[B.6]{B.6} instead varies computation by layer and denoising step.

\ass{B.5}{Adapting the summary to each head}
Let $A_S$ denote attention normalized over the selected keys and $A_T$ the output after adding 2,048 geometric summaries with moment correction. We reuse selected logits to fit the mixture
\begin{equation}
 A_\alpha=A_S+\alpha(A_T-A_S),\quad 0\le\alpha\le1 .
\end{equation}
For $\Delta=A_T-A_S\ne0$ and dense target $Y$, least squares gives
\begin{equation}
 \alpha^*=\operatorname{clip}_{[0,1]}
 \frac{\langle\Delta,Y-A_S\rangle_F}{\|\Delta\|_F^2}.
\end{equation}
If $\Delta=0$ either output suffices. Within each layer of each of four two-minute recordings at different noise levels, we fit on the 16 even positions among 32 sampled queries and evaluate on the odd 16. Concatenating heads for cosine gives high-energy heads more influence. This split measures transfer to other positions in the same recordings. It does not establish transfer to new recordings.
\begin{atab}{17}{Static mixtures}{Both configurations meet both reference criteria on the reserved positions across 48 layers and four recordings.}{lrr}
 & Shared & Per head\\\midrule
Fitted coefficients &192&6,144\\
Lists probed &48&12\\
Individual keys &4,352&512\\
Candidate bound &16,320&4,080\\
Minimum cosine &.99064&.99116\\
Maximum NMSE &.01953&.01963\\
\end{atab}
The per-head version uses 11.8\% as many individual keys and 25\% as many candidate slots. Both calibration and search vary. For 512 sampled queries routing and reconstruction take 1.062 and 0.433 s respectively. Index construction adds 0.733 s for the smaller configuration, giving 1.166 s if serial and uncached. Without the corresponding setup time for the larger configuration, total costs cannot be compared. In a 481-frame generation using the fitted coefficients, final latent NMSE is 0.380 and decoded SSIM is 0.852.

\ass{B.6}{Adapting the budget to the denoising step}
Table~\ref{t:gen} intervenes in layers 0--39 of zero-based passes 8--10. Here we vary depth and splits per level. On seven layers from four clips, moving from $(D,B)=(16,256)$ to $(13,224)$ cuts stored nodes from 130,816 to 16,320. At layer 37 in one recording, dense-relative NMSE rises by 0.0192. Restoring depth 16 with 164 splits per level brings the increase within 0.01.

\begin{atab}{18}{Layer 37 exception on GB10}{The reference uses $(16,256)$ throughout. Both candidates use $(13,224)$ except at the indicated calls, which use $(16,164)$.}{lrr}
Exception & Every pass & Pass 9 only\\\midrule
Latent cosine &.96185&.99931\\
Latent NMSE &.07607&.00138\\
Frame SSIM &.94539&.99707\\
Local RGB SSIM &.86057&.98564\\
DINO cosine &.96153&.99405\\
Pipeline speed ratio &$1.441\times$&$1.459\times$\\
\end{atab}
On this 97-frame shot we applied the exception either at every update or only at pass 9 of eleven, the closest noise match. Pass 9 alone gave higher agreement on every listed quality metric. It took 1,529 s versus 2,231 s for the original sparse model. The 0.99707 SSIM measures agreement with that sparse reference. This single scene cannot establish an optimal schedule across shots.

\ass{B.7}{Joint variation of selection and cell count}
The exhaustive rankings in Table~\ref{app19} remove candidate-search error. Among the twelve 97-frame configurations the minimum latent NMSE is 0.279961 with SSIM 0.803817 at $K=222$, $R=2{,}048$. At that cell count, increasing $K$ from 111 to 222 raises SSIM from 0.69829 to 0.80382. Doubling $K$ again lowers it to 0.71073.
\begin{atab}{19}{Centroid budget sweep}{The \studydata{support}{support.csv} records give selected keys $K$, residual cells $R$, latent cosine and NMSE, decoded SSIM and time. See Appendix~\hyperref[B.2]{B.2} for the separate duration sweep.}{rrrrrr}
$K$ & $R$ & Cosine & NMSE & SSIM & Sec.\\\midrule
\multicolumn{6}{l}{\textbf{97 frames}}\\
111&256&.68327&.64588&.46184&87.3\\
111&512&.72272&.56400&.52933&96.9\\
111&1,024&.80481&.39121&.70011&114.2\\
111&2,048&.80464&.39002&.69829&143.2\\
222&256&.71669&.58421&.51757&101.8\\
222&512&.72025&.56515&.52045&112.1\\
222&1,024&.85847&.28184&.79966&129.1\\
222&2,048&.85934&.27996&.80382&157.8\\
444&256&.75482&.49505&.61011&122.7\\
444&512&.76914&.46346&.63815&134.2\\
444&1,024&.80996&.37828&.70989&152.2\\
444&2,048&.81011&.37789&.71073&182.0\\\midrule
\multicolumn{6}{l}{\textbf{241 frames}}\\
529&1,024&.79330&.41252&.85002&420.02\\
529&2,048&.94693&.10582&.96343&528.93\\
\end{atab}

\ass{B.8}{Moment estimates}
For a residual cell let $s^2_{ra}$ denote the variance of key coordinate $a$ and $C_{ra}$ the covariance of key and value coordinate $a$, under a uniform draw. A diagonal approximation gives
\begin{align}
 \log\hat Z_r&\simeq\log c_r+\frac{q^\top\bar k_r}{\sqrt d}
             +\frac{1}{2d}\sum_a q_a^2s_{ra}^2,\\
 \hat v_r&\simeq\bar v_r+q\odot C_r/\sqrt d .
\end{align}
The full first-order value term is $\operatorname{Cov}_r(v,k)q/\sqrt d$ and includes cross-coordinate effects. Both corrections vanish for singletons. Exact centering and averaging conventions in the archived implementation are unavailable. The evaluated parent score uses variance only for selecting splits.

\ass{B.9}{Residual error by layer}
Regrouping the rows of Figure~\ref{fig:time} by layer gives the largest NMSE at layer 32 (0.03142), about 1.79 times that at layer 39 (0.01758). For nonzero vectors with norm ratio $r=\|\hat y\|/\|y\|$ and cosine $c$, relative squared error is $r^2+1-2rc$. Averaging this expression gives different weights than pooling target energy.
\begin{atab}{20}{Six-layer panel}{Each layer contributes 256 sampled positions. Cosine averages per vector. Pooled NMSE weights errors by target energy.}{lrr}
Layer & Cosine & NMSE\\\midrule
0&.987982&.008404\\
8&.998407&.004685\\
16&.995357&.010128\\
24&.992248&.018243\\
32&.987606&.031418\\
39&.993839&.017581\\
Aggregate&.992573&.016741\\
\end{atab}

\ass{B.10}{Bounds on refinement work}
The geometric split rule on the $361\times12\times20$ grid gives 58,288 cells before subtraction at depth 16, including 36,656 singletons. Adding 1,536 terms gives a cap of 59,824. Selection can empty cells. The adaptive bounds count final terms. At $B=256$, up to 4,544 cells can be evaluated before search and correction costs are included.
\begin{atab}{21}{Maximum widths}{The tree starts with 64 cells and ends by depth 16. $B$ bounds splits per level. $B_c$ denotes the separate content-search path budget.}{rrrr}
$B$ & Summaries & $K=512$ & $K=1{,}536$\\\midrule
128&1,280&1,792&2,816\\
256&2,304&2,816&3,840\\
512&4,096&4,608&5,632\\
\end{atab}

\ass{B.11}{Learned selection in the refinement study}
The six-layer panel uses a learned selector. The 48-layer panel uses flat content lists and the minute-long generation uses the recursive configuration. The same summarizer can receive different residual keys in these settings.

For each head a controller scales the unit query $\bar q$ and distributions over object and memory prototypes $\pi_q^O,\pi_q^M$ by positive coefficients. Normalize the concatenation to obtain
\begin{equation}
 \phi_q=\operatorname{norm}\bigl[\sqrt{a_c}\bar q,
 \sqrt{a_o}\pi_q^O,\sqrt{a_m}\pi_q^M\bigr].
\end{equation}
The key descriptor uses a motion bias for objects and a time bias for memory. Ranking by $\phi_q^\top\phi_k$ preserves content as one component while allowing state to alter the order. For 86,640 positions we open 12 of 294 regions and retain 112 of their $12\times16$ subregions. Each has at most 19 keys, giving 2,128 candidates. The first 512 and first 1,536 positions of a common order give nested sets.

\hd{Supervision}The teacher supplies its top 3,072 scores. A listwise objective weights entries by teacher probability, a margin separates entries across the selection boundary, and a reconstruction loss compares the soft prediction to the dense output. We use eight queries per update for 192 updates covering the layer and capture combinations. AdamW uses FP32 master weights, learning rate $10^{-5}$, weight decay $10^{-4}$ and gradient norm limit one.

\hd{Limits of the split}Within each recording the selector fits positions 0--191 and reserves 192--255. Capture, pass, layer and query identifiers linking this split to the twelve development queries and the 1,536 positions in Table~\ref{app20} are incomplete. Equal counts establish neither overlap nor independence. If all six layers used the same indexed positions, only $6\times64=384$ would be reserved. Their NMSE cannot be recovered from layer averages without separate error and target energies.

\ass{B.12}{Features for retrieval}
We compare descriptors on two reserved positions per field for 16 fields from four captures. These 32 positions share inputs, seed and routing structure across methods. Only selected terms contribute to the comparison.
\begin{atab}{22}{Routing features}{Four descriptors on 32 sampled queries from 16 fields, using selected keys alone. Recall measures overlap with teacher top keys. Mass is the dense probability of the chosen set. State combines object and memory features.}{lrrrr}
Descriptor & Recall & Mass & Cosine & NMSE\\\midrule
\multicolumn{5}{l}{512 individual keys}\\
Projected&.2483&.1877&.8879&.3210\\
Projected + state&.2457&.1997&.8974&.3126\\
Original&.2885&.2048&.8965&.3028\\
Original + state&.2756&.2124&.9013&.3022\\\midrule
\multicolumn{5}{l}{1,536 individual keys}\\
Projected&.2129&.2097&.9092&.2375\\
Projected + state&.2036&.2207&.9178&.2305\\
Original&.2380&.2269&.9174&.2207\\
Original + state&.2227&.2333&.9221&.2192\\
\end{atab}
At 512 keys adding state to original directions reduces recall by 0.0129 yet increases mass by 0.0076. After 192 updates, selected-only NMSE falls from 0.3022 to 0.2972 at $K=512$ and from 0.2192 to 0.2153 at $K=1{,}536$ despite a small decrease in mass at each budget. We freeze this selector for the paired refinement study.
\begin{atab}{23}{Training the combined descriptor}{The same cached inputs before and after 192 updates. Summaries are excluded.}{lrrrr}
&\multicolumn{2}{c}{512 keys}&\multicolumn{2}{c}{1,536 keys}\\
&Before&After&Before&After\\\midrule
Recall&.2756&.2813&.2227&.2289\\
Mass&.2124&.2116&.2333&.2330\\
Cosine&.9013&.9019&.9221&.9226\\
NMSE&.3022&.2972&.2192&.2153\\
\end{atab}

% Section source: C
\asec{C}{Learning Through Denoising}
\ass{C.1}{Local errors and final states}
Write one reference update as $x_{p+1}=F_p(x_p)$ and define $e_p=\hat F_p(x_p)-F_p(x_p)$. For a locally smooth candidate with $J_p=D\hat F_p(x_p)$, the first-order perturbation obeys $\Delta x_{p+1}\simeq J_p\Delta x_p+e_p$. Starting from identical inputs gives
\begin{equation}
 \Delta x_L\simeq\sum_{p=0}^{L-1}J_{L-1}\cdots J_{p+1}e_p ,
\end{equation}
with the empty product equal to the identity. An early error can be amplified or attenuated. Discrete retrieval near a tie can invalidate this linearization. This interpretation of Table~\ref{app18} is qualitative. The comparison reports no Jacobian estimates.

\ass{C.2}{Gradient replay}
Let $g_{lq}$ be the derivative of a velocity loss with respect to the attention output at layer $l$, query $q$, on a recorded trajectory. For query sets $\mathcal Q_l$ the surrogate
\begin{equation}
 \mathcal L_{\rm replay}=\sum_l\sum_{q\in\mathcal Q_l}
 \langle\operatorname{stopgrad}(g_{lq}), A_\theta(Q_{lq},K_l,V_l)\rangle
\end{equation}
compares estimators at one operating point. Changes in inputs or sufficiently large parameter updates can invalidate the recorded derivatives.

Two implementations on a 97-frame test agreed to cosine at least 0.9997 in state space and shared 99.48\% of selected keys, yet the reported terminal-loss gradients had cosine 0.0494. The differentiation target, precise objective and pairing protocol for this diagnostic are incompletely specified. We therefore restrict replay to derivatives matched to their own forward inputs. At pass 8 one two-minute recording preserves inputs from all 48 layers and matched gradients only for layers 34--47. The remaining inputs support comparisons of forward outputs.

\ass{C.3}{Full-field reverse computation}
An independent two-minute test used 361 latent times, an attention adapter, a learned ranker, a moment estimator and a refinement controller. The loss was velocity MSE. Checkpointing groups of four blocks and recomputing projected features in blocks of 512 tokens enabled the reverse pass on an H200. The forward computation took 4,268 s. Diagnostics were reached 24,771 s after launch. The difference includes unitemized work and cannot be used as a reverse-pass time.

The 6,215-parameter controller operates in layers 0--39 on passes 8--10. Sampling passes uniformly can select an active pass. For a uniform average of per-pass objectives, an inactive pass can correctly contribute zero direct gradient. An objective conditional on active passes instead requires sampling or weighting for that subset. The measured pass was inactive and no optimizer update followed.

\ass{C.4}{Separating steps from attention cost}
A schedule study used 125 twenty-second scenes with distinct seeds from 40 semantic families. The training, validation and test partitions contain 92, 15 and 18 scenes from 30, five and five disjoint families, respectively. Eleven transitions per scene from a sparse teacher give 1,375 transitions. Retaining the first and last calls of each stage yields one four-call, seven five-call and 21 six-call schedules. Three ridge penalties give 87 fits. We weight recursive prediction errors by the number of original calls represented in each interval.
\begin{atab}{24}{Cached schedule comparison}{Retained positions are one-based. The teacher predictions are recorded.}{llr}
Calls & Retained positions & Weighted NMSE\\\midrule
4&1, 8, 9, 11&.462003\\
5&1, 3, 8, 9, 11&.448342\\
6&1, 2, 3, 8, 9, 11&.435579\\
\end{atab}
Worst-interval error rose from 0.71736 at four calls to 0.88833 at six. The reported paired bootstrap interval for mean gain, $[-0.88\%,8.42\%]$ at 95\%, includes zero. The schedule pair, split, resampling unit and exact gain definition are not recoverable from the summary, limiting inference.

A separate live one-second test retained calls 1, 8, 9, 10 and 11, a different schedule from Table~\ref{app24}. Time fell from 132.62 to 93.87 s with SSIM 0.56685. All primary minute-scale results use eleven evaluations.

\ass{C.5}{Predicting denoising endpoints}
A direct map predicts the teacher endpoint $x_v$ from $x_u$. A recursive map composes estimates of intervening updates. Direct supervision includes the net effect of updates that partially cancel. The records describe four endpoint transitions for four retained evaluations. Four positions define three interior gaps. A possible boundary transition and the correspondence between endpoint and call indices are unspecified.

\begin{atab}{25}{Direct endpoint prediction}{Four retained evaluations. GB10 timings measure only the correction at the two resolutions of a 20-second run.}{lrrr}
 & Baseline & Linear & Quadratic\\\midrule
Coefficients &---&3,584&14,336\\
Test NMSE &.72344&.52427&.52412\\
Stage 1 (ms)&---&1.69&7.89\\
Stage 2 (ms)&---&8.89&33.89\\
\end{atab}
The linear map with ridge penalty $10^{-4}$ reduces endpoint NMSE by 27.53\%. The quadratic map uses four times as many coefficients for a pooled NMSE difference of 0.00015. Its mean paired gain is 0.064\%, with a 95\% interval of $[-0.126\%,0.265\%]$ over 10,000 bootstrap resamples. Averaging paired percentage gains differs from comparing pooled errors. Table~\ref{app24} measures a separate interval-weighted objective.

\ass{C.6}{Grouped attention for LTX-2.5 audiovisual generation}
The grouped implementation uses a frozen LTX-2.5 transformer. The public \href{https://huggingface.co/SunsetOnCordoba/subquadratic-video-attention-ltx-2.5}{128-probe release} corresponds to this study. Video self-attention uses 512 centroids, up to 128 probes and at most 5,000 individual keys. Audio self-attention scores all keys through 1,024 tokens and routes to 256 above that limit.

We capture six sites per layer across 48 layers and eleven passes, yielding 3,168 contexts. During correction fitting the candidate output advances the trajectory. Dense targets for sampled queries use all keys at those same states. The reported mean and maximum NMSE on reserved queries are $1.06\times10^{-4}$ and $3.77\times10^{-4}$. The averaging unit and degree of clip-level separation are unspecified.

\hd{Repeatability}Parallel insertion can change the order of keys in a bucket. Stable segmented radix packing reproduced output tensors bit for bit across 528 video self-attention contexts. Two five-second runs yielded identical encoded video files. Both checks apply to the tested setup.
\begin{atab}{26}{Audiovisual generation}{Corrected 128-probe model against same-seed dense outputs. Video metrics use decoded frames.}{lrr}
Metric & 5 seconds & 20 seconds\\\midrule
SSIM &.80049&.84379\\
PSNR (dB)&23.91&27.63\\
Endpoint SSIM &.92095&.96205\\
Final quarter SSIM &.92240&.97118\\
Audio cosine &.88187&.93241\\
Variance ratio &.99077&1.01455\\
Motion ratio &1.04632&.99691\\
\end{atab}
The 20-second clip has 501 audio tokens and fits within the exact audio limit. Its motion and variance ratios are 0.996908 and 1.01455 while frame SSIM is 0.843791. Near-unit aggregate ratios do not establish frame agreement. The \studydata{audiovisual}{released table} lacks the precise endpoint definition, alignment procedure and formulas for both ratios.

% Section source: D
\asec{D}{Implementation and Scaling}
\ass{D.1}{Building the index}
For each head, cosine preferences over 512 prototypes determine primary and secondary assignments under capacity constraints. Secondary assignment excludes the primary home. Stable preference rounds and deterministic filling resolve remaining capacity. Processing four heads together reduced construction on the recorded layer-32 field from 3.745 to about 3.1 s.

For a fixed shape a CUDA graph normalizes queries, ranks prototypes, merges and deduplicates postings, evaluates original dot products and returns 512 distinct indices. Warm execution on 256 queries fell from 53.0 to 18.6 ms with identical selections. The timer excludes graph construction.
\begin{atab}{27}{When to refresh cached data}{Geometry depends on the grid. Even with fixed keys, changing values requires new value sums.}{ll}
Quantity & Depends on\\\midrule
Parent and child indices & Grid and depth range\\
Content assignments & Head and key field\\
Counts and key moments & Grid and key field\\
Value sums & Grid and value field\\
Selected indices & Query, head and index\\
Residual partition & Query, head and selection\\
\end{atab}

On 86,640 keys a flat index with a moment estimator took 6.74 s to build and evaluate 4,096 queries. Construction took 3.58 s, routing 0.46 s and reconstruction 2.66 s. These components sum to 6.70 s. The profile leaves 0.04 s unattributed. Each additional query shares the index but requires its own residual estimate.

\ass{D.2}{Evaluating the active cells}
A depth-16 grid has 65,536 possible slots. With at most 256 splits per level a query visits at most 512 children at the next depth. We store the current identifiers and a running reduction for terminal terms. Sorting the active identifiers lets us locate selected ancestors without a depth-sized lookup table. The correction kernel accumulates counts, keys, squared keys and values for those ancestors and subtracts them before scoring.
\begin{atab}{28}{Geometric refinement on an H200}{512 queries against 86,640 keys, in chunks of 128. The two rows report peak GPU allocation for the hierarchy.}{lrr}
Implementation & Time (ms)& Peak GiB\\\midrule
Separate operations &809.9&20.88\\
Fused reduction &250.2&14.77\\
\end{atab}
The fused reduction cuts kernel time by a factor of 3.24. Separate measurements give 38.3 ms for building the geometric tree and 58.9 ms for routing 512 queries. These timings exclude fitting the content index.

Generating topology tables for the $361\times12\times20$ grid in Python took 15.6 s. We cache by grid, depth range and device. With topology resident, updating the statistics took 13--56 ms. Removing statistics specific to a learned splitter reduced storage from 13.42 to 9.64 GiB.

A full attention evaluation at layer 32 processed 86,640 queries against 86,640 keys in 339 chunks of at most 256. It took about 75 s including initial compilation and topology construction, with observed peak use near 65.5 GiB. This measures the attention operation within a layer.

\hd{One complete update}In a separate trial at the first low-resolution update of a two-minute generation we changed the scheduling of selected-vector correction to tiles of 64 positions and 32 features with eight warps. Across 48 layers and six sites, elapsed time fell from 668.875 to 646.235 s. The output latent matched bit for bit. The 3.38\% saving concerns this update alone.

\ass{D.3}{Distilling the hierarchy}
A student retains 512 individual terms and predicts the residual numerator and mass from 256 disjoint blocks. The teacher uses depth 13 and at most 224 splits per level. On a two-minute layer-32 recording the split is 48 fitting and 16 evaluation queries. After 100 updates, NMSE against the tree falls from 0.00891 to 0.00697 and against dense attention from 0.04769 to 0.04141. The reduction alone takes 34.2 ms for the student and 926 ms for the tree over all 64 queries, before retrieval.

Across 48 layers the mean reserved-query error against the teacher falls from 0.02061 to 0.00953 after 100 updates per layer and to 0.00546 after 300. For duration adaptation we freeze the original weights and multiply a learned correction by $\tau(n)=\log(n/86640)$. This factor vanishes on the original field regardless of the new weights. We fit 396,288 added parameters on two shorter traces per layer. On a separate 3,840-key trace per layer dense-relative NMSE falls from 0.02776 to 0.01466. Layer 0 gives the maximum, 0.20769.
\begin{atab}{29}{Student projection width}{Errors average the short validation fields. Time covers the layer-32 student on 3,840 queries including search.}{rrrrr}
Width & Params & Dense NMSE & Tree NMSE & Sec.\\\midrule
32&1.99M&.01720&.01741&3.522\\
64&2.78M&.01400&.01362&3.526\\
128&4.36M&.01269&.01214&3.521\\
2,048&51.73M&.01466&.01339&3.593\\
\end{atab}
Reducing width from 2,048 to 128 cuts the parameter count by 91.6\% and time by only 2.0\%. The student still needs each query's indices to subtract the selected contributions. A dense measurement at this length is recorded as 2.81 ms. The record does not establish matching device, precision, head count, setup or timing boundaries with the 3.521 s student measurement. We cannot infer a speed ratio from these entries.

\ass{D.4}{Alternatives to iterative clustering}
On GB10 a BF16 FlashAttention control takes 1.361 s with 86,640 queries and keys, 32 heads and width 128. A separate learned blockwise implementation takes 17.625 s. Its sparse-side precision and setup boundaries are incompletely specified. Index construction is reported as 7.482 s, including 2.465 s for posting trees. Flat lists shorten construction to 4.587 s.

Four 10-bit random sign tables take 0.071 s to build and give NMSE 0.154 with up to 9,348 candidates. Eight tables take 0.523 s and give 0.0796 with up to 14,846. Both table count and candidate budget change.

\hd{Resident neural selector}At layer 0 a fixed block selector took 1.219 s after 9.679 s of graph construction, versus 1.379 s for dense attention. It had lower error than the geometric reference at three of seven layers. The ordering reverses between layers 0 and 5.
\begin{atab}{30}{One block selector across seven layers}{Dense-relative NMSE on matched recorded queries. The neural variant selects 24 of 56 components.}{rrr}
Layer & Fixed neural & Geometric\\\midrule
0&\textbf{.01446}&.06993\\
3&\textbf{.00657}&.00964\\
5&.07174&\textbf{.00555}\\
23&.02277&\textbf{.01812}\\
30&\textbf{.01941}&.01987\\
32&.02622&\textbf{.01735}\\
37&.02958&\textbf{.02585}\\
\end{atab}
Selecting 64 of 72 components at layer 5 changes both capacity and selection count. It gives NMSE 0.00368 and resident time 2.364 s compared with 1.357 s for its dense control.

\ass{D.5}{Grouped reads with independent retrieval}
A separate bucket implementation, like PQRS~\src{pqrs}{16}, schedules work around selected key groups. Fit 512 spherical centroids per head on a separate corpus. Assign each key to one bucket and score occupied buckets by count-weighted centroids. For each query $i$ take the shortest ranked prefix $\mathcal B_i$ containing \emph{at least} 5,000 keys. Replace selected buckets by their individual pairs. Others retain Eq.~\eqref{eq:mass}. Complete buckets can overshoot the target. The mean is 5,311.99 individual keys and the observed maximum is 9,126. The LTX-2.5 integration in Appendix~\hyperref[C.6]{C.6} instead caps this count at 5,000.

On layer 5 the selected-only NMSE ranges from 0.252 to 0.266. With counted summaries the recorded value is 0.00193. Table~\ref{app31} reports 0.00215 for single-query routing. The precise relation between these records and the origin of the 0.00555 comparison criterion are unresolved. Four adjacent queries sharing a selection give 0.00526.
\begin{atab}{31}{Two uses of a tile}{Panel A forces adjacent queries to share a selection. Panel B preserves individual routes and times the exact reduction alone.}{rr@{\hspace{10pt}}rr}
\multicolumn{2}{c}{\textbf{A. Shared selection}}&\multicolumn{2}{c}{\textbf{B. Shared reads}}\\
Queries& NMSE & Queries & Seconds\\\midrule
1&.00215&4&1.923\\
4&.00526&8&.975\\
16&.10261&16&.517\\
64&.15983&32&.325\\
256&.19336&&\\
1,024&.20998&&\\
\end{atab}

To reuse reads with independent selections, invert the assignments to form $I_b=\{i:b\in\mathcal B_i\}$. Pack up to 32 such queries into a tile and load the bucket once. For each nonempty partial result define $a_b=\log Z_b$ and $o_b=N_b/Z_b$. Include unselected summaries as one more part and merge for each query by
\begin{equation}
 y_i=\sum_b\exp\bigl(a_b-\log\sum_c e^{a_c}\bigr)o_b.
\end{equation}
Each query keeps its own denominator. Increasing tile size from four to 32 reduces the exact reduction from 1.923 to 0.325 s, excluding grouping and merging.
\begin{figure}[htb]\centering
\includegraphics[width=\linewidth]{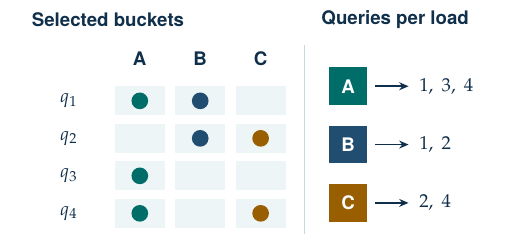}\par
\raggedright\fcap{chart8}{Sharing reads across independent routes}{Queries 1, 3 and 4 request bucket A. A single load serves all three while the other requested buckets can differ.}
\end{figure}

\ass{D.6}{Layer and generation time}
On three reserved layer-5 corpora with 86,640 keys the grouped implementation took 1.321--1.327 s with NMSE 0.00191--0.00258. Its recorded times were 97.82--98.64\% of dense time. The device, synchronization and setup conventions for the paired measurements are incomplete. The primary field used 21.20 GB peak allocation, including 11.98 GB for partial outputs.
\begin{atab}{32}{Grouped execution on one two-minute field}{Component medians on the primary layer-5 corpus. Their sum and the measured dense time are different statistics.}{lr}
Operation& Seconds\\\midrule
Assign keys&.1224\\
Pool centroids&.0307\\
Route and summarize unselected buckets&.6849\\
Pack keys and values&.0129\\
Group edges and build descriptors&.0608\\
Build inverse slot map&.0193\\
Evaluate selected keys&.3255\\
Merge partial outputs&.0643\\\midrule
Component sum&1.3208\\
Dense FlashAttention&1.3503\\
\end{atab}
The \studydata{execution}{eight component medians} sum to 1.3208 s. Routing and summaries account for about 52\% of that sum, the selected reduction for 25\%. The sum need not equal median elapsed time and cannot reconstruct the three paired comparisons.

The separate LTX-2.5 integration in Appendix~\hyperref[C.6]{C.6} caps individual video keys at 5,000 with 128 probes. Short audio and text use exact attention within caps. Across 3,168 calls, a 20-second generation took 372.69 s versus 237.95 s for dense attention, or 56.6\% longer. Video SSIM was 0.8438 and audio cosine 0.9324. No trace allocates this end-to-end difference to specific kernels.

\ass{D.7}{Finite-length routing cost}
The largest list in a balanced four-way index requires
\[
 h=\max\left(0,\left\lceil\log_4\frac{\lceil n/P\rceil}{C}\right\rceil\right)
\]
subdivisions. At fixed $h$, padded leaf size grows as $\lceil\lceil n/P\rceil/4^h\rceil$. At $n=131{,}072$ a full coarse list has 256 keys and four 64-key children. One more key forces a child to size 65. With common-depth padding, each list can then have sixteen leaves and the path budget retains at most four.
\begin{figure}[htb]\centering
\includegraphics[width=\linewidth]{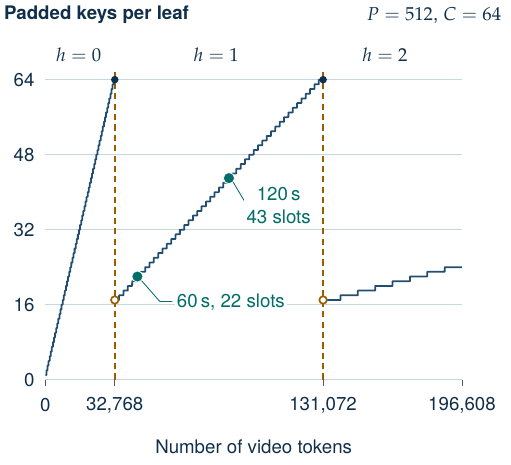}\par
\raggedright\fcap{chart9}{Padded leaf size as the tree deepens}{Each dashed threshold precedes a decrease from 64 to 17 slots. The one- and two-minute grids use 22 and 43 slots per leaf.}
\end{figure}

Between 10,800 and 86,880 synthetic tokens construction of the index grew from 1.965 to 6.473 s, construction of the geometric tree from 0.134 to 0.332 s and peak allocation from 3.28 to 8.28 GiB. Residual calculation for 32 queries took 0.1085--0.1308 s. For 256 queries, doubling 43,440 to 86,880 keys raised routing time from 0.237 to 0.482 s at the same subdivision depth. The latter field is slightly larger than the 86,640-key video grid. Two points within a level do not determine asymptotic growth.

\ass{D.8}{Deferring the values}
The parent priority needs only counts and first and second key moments. A separate optimization computes value means only at terminal cells. With the same FP32 accumulation order, the outputs matched bit for bit. For a tile size of eight, reported median tail time fell from 1.06747 to 0.97397 s (8.76\%). The timer boundaries and tile unit are incompletely specified. A value-aware controller could require value statistics before splitting.

\ass{D.9}{Kernel measurements}
On a synthetic field with 32 heads of width 128, 256 queries, 43,440 keys and 512 individual terms, sorting active identifiers and packing three FP32 correction arrays reduced total operation time from 2.953 to 2.855 s and peak allocation from 18.27 to 17.79 GiB. Outputs agreed bit for bit.

The isolated depth-16 lookup replaces a direct map by 512 candidate identifiers per row. On 2,048 rows it fell from 9.95 to 1.18 ms and 1.08 to 0.13 GiB. This narrower measurement excludes gathering and correcting values.
\begin{atab}{33}{Value correction kernel}{Four-warps time divided by two-warps time. Each arm uses 31 samples at fixed selection. The last column includes the rest of the warmed operator.}{rrr}
Keys & Refinement & Warm operator\\\midrule
10,800&$1.0464\times$&$1.0393\times$\\
43,440&$1.0439\times$&$1.0402\times$\\
\end{atab}
Four warps took 4.39--4.64\% longer for refinement and 3.93--4.02\% longer for the full warmed operator.

\ass{D.10}{Data and reproducibility}
The video results come from the July--September 2026 experimental record. The \href{https://github.com/oramada/subquadratic-video-attention}{reference repository} contains operators and selected measurements. The \href{https://huggingface.co/SunsetOnCordoba/subquadratic-video-attention-ltx-2.5}{LTX-2.5 release} provides the 128-probe model and site adapters for Appendix~\hyperref[C.6]{C.6}. Study-specific LTX-2.3 model states, activation banks and full training inputs remain private. Family citations alone do not specify exact frozen revisions and module inventories for every run. The record also lacks consistent head aggregation conventions across all panels. We give the conventions where known.

The minute-long generation retained its configuration and encoded video. The launch recorded local changes without preserving the patch. Detailed per-call tracing was disabled. The configuration establishes intended behavior and the timing is a single observation. No GPU inference was repeated for this revision.

\ass{D.11}{Controlled CPU experiments}
The CPU study uses \href{https://github.com/oramada/subquadratic-video-attention/tree/46bd706}{revision 46bd706}, PyTorch 2.5.1, FP32 and one AMD EPYC 9V74 thread. The exact invocation of the sampled-query driver is unavailable. An all-query demonstration has a different workload. Each trial uses one head of width 128 on $(3s+1,12,20)$.

\hd{Synthetic fields}Divide the grid into $12\times3\times4$ blocks, truncating the last temporal block. Draw independent standard normal vectors $a_b,b'_b$ per block and independent standard normal noise $e_j,f_j,g_i$. Set
\begin{align*}
 k_j&=\sqrt{1-\sigma^2}\,a_{b(j)}+\sigma e_j,\\
 v_j&=\sqrt{1-\sigma^2}\,b'_{b(j)}+\sigma f_j,\\
 q_i&=0.4a_{b(i)}+\sqrt{0.84}\,g_i .
\end{align*}
Each coordinate has variance one. Distinct same-block keys have correlation $1-\sigma^2$ and corresponding query and key coordinates have correlation $0.4\sqrt{1-\sigma^2}$. Both decrease with $\sigma$. This sweep changes feature correlation independently of any diffusion schedule.

\hd{Pairing}Seeds 41--43 define three fields per length. At fixed length we reuse draws across methods and noise levels. Round 48 equally spaced flattened positions to the nearest token and pool squared errors and target energies separately over seeds. The two-minute ablation fixes the exact top 1,536 indices. The duration sweep uses the balanced index with generation budgets. At four minutes, 16 paths visit all descendants of the 12 probed lists per table.

\hd{Timing}Each method runs once per seed in a fresh Linux process. Timing starts after input generation and matrix multiplication initialization. It includes applicable construction, search, geometric statistics and reduction in chunks of eight queries. The peak resident set includes Python, PyTorch and input creation through the timed call. Dense targets for error and overlap calculations follow timing. Machine load and scheduling affect these observations.

\hd{Comparators}At four minutes dense attention forms a $48\times173{,}040$ score array. The local implementation loops over queries, clipping a radius of 15 latent steps at the ends. Linear attention~\src{linear}{18} uses $\phi(x)=1+\operatorname{ELU}(x)$ and divides $\phi(q)^\top(\phi(K)^\top V)$ by $\phi(q)^\top\sum_j\phi(k_j)$. Pooling uses 2,704 count-weighted contiguous blocks of 64, counting the partial last block at its actual size. All inputs are projected without fitting.

At $\sigma=0.5$, both additional controls use 1,820 tiles of nominal size $8\times3\times4$. Aligning them with the generator's spatial boundaries gives NMSE 0.04765. Cyclically shifting by one row and two columns gives 0.73486. The four-path tree gives 0.14777. The aligned control uses knowledge of the generator, limiting generalization of the ranking.

% Section source: E
\asec{E}{Motion Routing and Experimental Details}
This separate sparse model uses assignments to guide retrieval and to pool appearance across the shot. A selected position can also contribute to an object slot. The disjoint partition and fixed-partition theorem in Section~5.3 apply to the hierarchy alone. Slot Attention~\src{slot}{8} and trajectory attention~\src{trajectory}{9} provide context for object grouping and motion-aware attention.

\ass{E.1}{Estimating identity across a shot}
When two objects cross, independent per-frame assignments can exchange their identities. We estimate two clusters jointly over the sequence. A network maps the head-averaged key at $i=(t,y,x)$ to an identity feature $e_i$ and foreground probability $f_i$. From learned initial vectors $s_m^0$ we update two slots $m\in\{1,2\}$ for $r=0,1,2$
\begin{align}
 a^r_{im}&=\sm_m(e_i^\top s_m^r/\tau),\\
 w^r_{im}&=f_i a^r_{im},\quad
 \bar s^r_m=\frac{\sum_i w^r_{im}e_i}{\epsilon+\sum_i w^r_{im}},\\
 s_m^{r+1}&=\operatorname{norm}\bigl((1-\gamma)s_m^0+\gamma\bar s_m^r\bigr).
\end{align}
The initial vector anchors each normalized update. All frames contribute to each estimate. The \href{https://github.com/oramada/subquadratic-video-attention/blob/main/src/video_attention/motion.py}{public implementation} defaults to three iterations and $\epsilon=10^{-6}$. The temperature and mixing gate are learned. The score scale of 10 and gate $\operatorname{sigmoid}(-4)$ are initial values. The two clusters reflect the two-subject training task.

\hd{Pooling appearance}In each head the final weights $w_{im}$ pool its projected keys and values across times,
\begin{equation}\label{eq:pools}
 (\tilde k_m,\tilde v_m)=\frac{\sum_i w_{im}(k_i,v_i)}
 {\epsilon+\sum_i w_{im}} .
\end{equation}
These pairs occupy two of twelve object slots. The other ten retain their original pooling rule. The layer combines routed tokens, local neighbors, object slots and memory slots, applies each source's scale and offset, caps the candidates and normalizes jointly.

\ass{E.2}{Motion-conditioned retrieval}
Let $u_i$ denote normalized image coordinates. Restricting each cluster to one time gives the observation
\begin{equation}\label{eq:position}
 o_{tm}=\frac{\sum_{i:t_i=t}w_{im}u_i}
 {\max(\epsilon,\sum_{i:t_i=t}w_{im})}.
\end{equation}
The corresponding feature mean and weight sum provide appearance and confidence. After two observations initialize a track, a gated recurrent unit updates $h_t$ using the previous state, detached identity features, confidence, time encoding, predicted motion and discrepancy $o_t-\hat p_t$. Suppressing the cluster index,
\begin{align}
 \hat v_{t+1}&=\operatorname{clip}(\hat v_t+\Delta v_\theta(h_t)),\\
 \hat p_{t+1}&=\hat p_t+g_\theta(h_t)(o_t-\hat p_t)+\hat v_{t+1}.
\end{align}
The gate sets the weight of the observation. The filter carries position, velocity, acceleration and hidden state forward. Clustering and retrieval remain bidirectional.

\hd{From tracks to keys}We interpolate position and velocity using $a_{im}$. The public default descriptor has 256 identity features, two assignments, three coordinates scaled to $[-1,1]$, four position and velocity entries and one foreground score, totaling 266. Separate rank-32 projections give unit vectors $r_i,b_i$. We rank groups $G$ of $\lceil\sqrt n\rceil$ consecutive keys by
\begin{equation}\label{eq:route}
 s(i,G)=\tau_r r_i^\top\operatorname{norm}\Bigl(\sum_{j\in G}b_j\Bigr).
\end{equation}
We expand up to 32 groups and retain up to 1,536 positions. Each head uses its own query and keys for individual scores. An earlier view outside the route can still contribute to pooled appearance. The diagram illustrates the two paths without tracing a particular patch.
\begin{figure}[htb]\centering
\includegraphics[width=\linewidth]{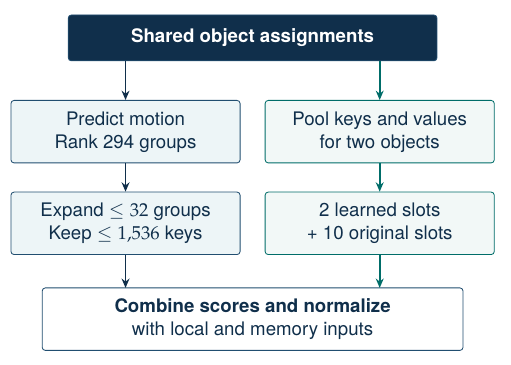}\par
\raggedright\fcap{chart10}{Two uses of one assignment}{At two minutes the motion model scores 294 groups per query. Two pooled key--value pairs also convey appearance from the shot.}
\end{figure}

\hd{Motion routing cost}With group width $b$, route dimension $d_r$ and at most $R$ expanded groups per query, work under bounded selection is
\begin{equation}
 O\left(n\lceil n/b\rceil d_r+nRb+nKd\right).
\end{equation}
Taking $b=\lceil\sqrt n\rceil$ gives $O(n\sqrt n)$ at fixed $d_r,R,K,d$. The filter takes one sequential step per latent time at fixed state width. Queries then select groups in parallel.

\ass{E.3}{Two minutes with motion routing}
A single train prompt and seed 7777 compare the original sparse checkpoint, motion routing with two changed object pools, and a wider adapter after 100 updates. There is no dense comparator. Positional encoding, reducer, token budget and initial noise are fixed. Each run follows its own trajectory for 2,881 frames at 24 fps. All three record 528 video self-attention calls across 48 layers and eleven updates, with zero logged dense fallbacks or blends.

We first train identity on crossing objects, freeze it while fitting motion and train the group scorer on frozen features. The teacher supplies a dense distribution over routing features. At inference we evaluate the mass captured by discrete groups. Assignments are recomputed at each layer so later states can revise earlier associations.
\begin{figure}[htb]\centering
\includegraphics[width=\linewidth]{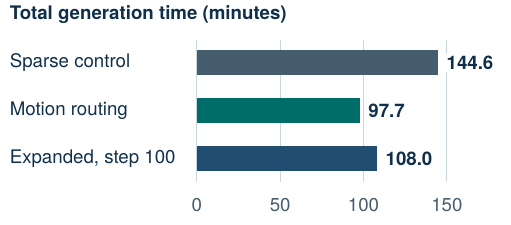}\par
\raggedright\fcap{chart11}{Time to generate and encode one two-minute shot}{One run per variant with the same prompt and seed. The joint change to routing and pooling reduced time by 32.46\% relative to the sparse control.}
\end{figure}

The \studydata{renders}{recorded times} are 8,676.41 s for the sparse control and 5,860.16 s for the motion variant. The 46.9-minute difference combines routing and pooling changes. Peak process memory was near 73 GiB for both. We compare first-frame DINOv2 similarity~\src{dino}{15} with red area and displacement because stationary scenes can retain high similarity.

\ass{E.4}{Optimization}
The expanded identity, motion and routing branches contain 42,341,574, 7,647,235 and 17,025 parameters, respectively. Their base learning rates are $10^{-6}$, $3\times10^{-5}$ and $10^{-5}$. After warm-up these rates decay to one tenth of their base values. Weight decay is $10^{-4}$ and the global gradient norm limit is 1.0. Noise levels are 0.2, 0.5, 0.8 and 0.95.

\ass{E.5}{Video measurements}
The prompt requests a continuous tracking shot of a red train crossing a snowy mountain bridge with consistent lighting and direction. The temporal maximum for positional encoding is 40. For normalized embeddings $h_t$, anchor similarity is $h_0^\top h_t$. The mean includes the first frame. The step-100 evaluation specifies 25 uniformly spaced samples. We cannot establish that all three evaluations use the same sampling count.

Color consistency equals one minus the mean total variation distance from the first frame's normalized histogram, with sixteen bins per RGB channel. A pixel with RGB intensities in $[0,1]$ qualifies as red for $R>0.28$, $R>1.28G$, $R>1.18B$ and $R-G>0.07$. A valid frame contains more than eight such pixels. We average red area on valid frames and Euclidean centroid displacement on adjacent valid pairs. Red background pixels can affect both proxies. The evaluation script defaults to a width of 160 pixels. The actual invocation, frame stride and valid-pair counts are unavailable.

The peak cut score combines adjacent histogram change with structural dissimilarity. Frame difference measures mean absolute change between successive frames.

\ass{E.6}{Attention measurements}
The main attention study uses the pooled energy ratio in Section~3.4. Appendix~\hyperref[B.1]{B.1} gives the query offsets and frequency protocol. The motion study also measures coverage relative to a routing teacher and agreement between soft and discrete selection. A ranking in that feature space need not reproduce a particular head's attention output.

\ass{E.7}{Training and validation losses}
The 100-step pilot reports two held-out 120-second segments at four noise levels. Each comparison reuses 1,024 queries within a sample. All three branches had finite nonzero root mean square gradients. Training took 102.90 s on GB10 with cached inputs. The relation of these two segments to the eight validation segments in Appendix~\hyperref[E.12]{E.12} and the precise aggregation split for Table~\ref{app34} are undocumented.
\begin{atab}{34}{Learning on two-minute segments}{Step 0 is the expanded model before optimization. Higher coverage and agreement indicate closer correspondence. The other quantities are losses or squared errors.}{lrr}
Measure & Step 0 & Step 100\\\midrule
Total objective&9.61081&8.65628\\
Identity&3.71590&3.71165\\
Assignment&3.39591&3.39175\\
Motion&3.17690&2.23572\\
Position&2.42121&1.48728\\
Velocity&.29317&.29368\\
Acceleration&.41872&.42043\\
Direction&1.01260&.97818\\
Relative coverage&.62185&.62437\\
Soft-to-hard agreement&.97797&.97443\\
Top-$K$ agreement&.31993&.32275\\
Dense-output MSE&.36357&.36334\\
\end{atab}
The position term decreases by 0.93393 and motion loss by 0.94118. Velocity and acceleration errors increase by about 0.174\% and 0.408\%. Dense-output MSE falls from 0.36357 to 0.36334. These simultaneous changes cannot isolate how position learning affects routing.

\ass{E.8}{Timing the train comparison}
Both runs share step-154 weights for the base sparse module. Stage one took 1,888.11 and 1,550.16 s. Stage two took 6,685.36 and 4,207.22 s. The second stage accounts for 2,478.14 of the 2,816.25 s saved, or 88.0\%. Subtracting both stages leaves 102.94 and 102.78 s respectively. Encoding alone took 72.58 s for motion routing. Process resident memory and peak GPU allocations in the kernel studies have different scopes.

\ass{E.9}{Controlled training of the motion model}
The controlled scenes contain two crossing foreground objects. Masks provide training targets and evaluation labels. At inference the model estimates positions from features alone.

\hd{Identity}We fit on 45 scenes and select the checkpoint at update 250 on five development scenes. Five new scenes with seeds 71106--71110 give mean assignment accuracy 99.23\%, minimum 99.03\% and slot switching rate 1.19\%. For corruption we mix clean latent $z$ and noise $\epsilon$ as $z_\sigma=(1-\sigma)z+\sigma\epsilon$.
\begin{atab}{35}{Identity under controlled corruption}{Mean assignment accuracy on five held-out scenes.}{lrrrr}
$\sigma$&.20&.50&.80&.95\\\midrule
Accuracy (\%)&99.23&97.97&77.46&57.56\\
\end{atab}

\hd{Motion}With identity frozen, the filter at update 30 placed the highest-ranked position within the target neighborhood in 71.48\% of development cases and 63.15\% of held-out cases. A recorded velocity gain of 29.44\% against zero movement lacks the underlying metric, denominator and sign convention. It cannot support a quantitative comparison. Assignment accuracy and neighborhood hits also use different success criteria.

\hd{Retrieval}We sample 128 queries per scene from 14,640 tokens and train against a dense softmax over frozen routing features. The margin compares the mean teacher score of the top 1,536 keys with the mean of the next 1,536. A boundary gap uses only ranks $K$ and $K+1$ and may be large or small. After 40 updates the reported held-out cosine between soft weighting and discrete selection was 0.9891. Its averaging convention is unknown.

\ass{E.10}{Coverage at a fixed budget}
For teacher probabilities $p_j^*$, predicted indices $S$ and teacher top-$K$ set $S^*$, define
\begin{equation}
 C_K=\frac{\sum_{j\in S}p_j^*}{\sum_{j\in S^*}p_j^*}.
\end{equation}
In the initial evaluation the best 1,536 keys carried 66.08\% of the mass on average. A separate held-out evaluation gave relative coverage 0.9623 and index overlap 0.7557. Combining these numbers across evaluations would not recover held-out absolute mass. Coverage and overlap do not identify individual weights on exchanged keys.

Ten joint updates blocked gradients from motion into identity and from routing into both upstream branches. The resulting 12.27-million-parameter model supplies the two-minute motion route.

\ass{E.11}{Transfer to the video transformer}
Training uses 128-channel video autoencoder latents. Generation uses the 128-channel head average of current keys, without object labels. For the expanded model we increase identity width from 2,048 to 4,845 and recurrent state width from 128 to 1,024. We copy existing blocks, zero new output columns and retain the rank-32 router. Before training the wider model reproduced identity and motion outputs exactly on the test tensors.

\ass{E.12}{Dataset and optimization}
The pilot used 32 training and eight validation segments from Ego4D~\src{ego}{14}, disjoint by participant. Each covers two minutes. We selected the two most observable pseudo-tracks. The track generator, observability score and use of held-out annotations in ranking are unspecified, limiting replication of the selection protocol.

Each of 100 updates compares 1,024 sampled routing queries to all 86,640 keys for supervision. The loss combines assignment and contrastive identity objectives, trajectory prediction, a routing margin and penalties for departure from source assignments and routes. AdamW uses ten warm-up steps and cosine decay with rates in Appendix~\hyperref[E.4]{E.4}.

\ass{E.13}{Selection targets and baselines}
Let $p_{hij}$ be dense probability from query $i$ to key $j$ in head $h$. A shared set of size $K$ maximizing mean captured probability across $H_{\rm heads}$ heads is
\begin{equation}
 S_i^{\rm shared}=\operatorname{TopK}_j
 \frac{1}{H_{\rm heads}}\sum_{h=1}^{H_{\rm heads}}p_{hij}.
\end{equation}
An exchange of a selected key for an unselected one of larger mean strictly increases the objective. Per-head routes maximize captured probability independently. Both oracle constructions require dense scores and ignore the values that determine output error.

\hd{Screening operators}The search varies selection, sharing across heads, allocation to queries, local edges, residual representation, normalization and accumulation precision. Four clips and noise levels 0.15, 0.35, 0.65 and 0.85 appear in 192 layer--clip conditions. This count is consistent with four paired settings across 48 layers. A full crossing would give 768. The mapping is unavailable, so independent clip and noise effects cannot be inferred.

\begin{atab}{36}{Screening the search space}{Each row has its own nondominated set. The middle row allows oracle selection. The final row requires implementable selection and representation.}{lrr}
Admissible choices & Tested & Nondominated\\\midrule
All, including dense&21,121&1,441\\
Available representation&17,281&939\\
Complete operator&141&116\\
\end{atab}
The 21,121 choices include 21,120 candidates and one dense reference. An operator is dominated if another is at least as good on every coordinate and strictly better on one. The reduction across 192 conditions, full objective directions and treatment of ties are unavailable. The reported counts cannot reconstruct the frontier.

Replacing the frozen selector with shared probability ranking raises captured mass in 462 of 462 paired design comparisons. The median increase is 0.3735 and the median decrease in NMSE is 0.3343. Grouped-head or per-head selection improves mass coverage in all 3,762 comparisons against a shared route. These designs reuse four clips. The main summary study ranks per head, whereas motion routing shares group scores across heads.

\ass{E.14}{Evaluation protocol}
\hd{Fixed inputs}We sample queries and compute dense targets against the entire key bank before the frozen output projection. Unless specified otherwise the reference thresholds are 0.99 cosine and 0.02 NMSE.

\hd{States from a running model}Several operators evaluate the same inputs during denoising. Only the active operator advances the trajectory. The others therefore see the effects of earlier decisions by that operator.

\hd{Independent trajectories}We fix prompt, seed and decoding geometry. Each model consumes its own previous state. We compare final latents, decoded frames and motion. SSIM and peak signal-to-noise ratio (PSNR) quantify agreement with a reference. No human preference judgment follows from these metrics.
\begin{figure}[htb]\centering
\includegraphics[width=\linewidth]{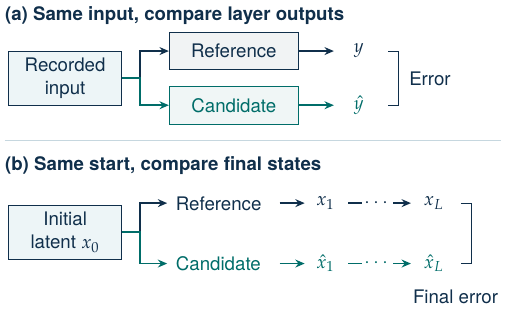}\par
\raggedright\fcap{chart12}{Local and accumulated error}{(a) Identical queries, keys and values isolate one operation. (b) After $x_0$ each model follows its own states for $L$ steps.}
\end{figure}

A sample of 256 queries can access two minutes of keys while requiring far less work than a full attention call. A full attention call still omits projections, feed-forward layers, decoding and repeated denoising.

\ass{E.15}{Train generation settings}
All three runs use the step-154 sparse checkpoint and the same eleven-update schedule. The expanded motion variant adds the runtime cost of wider networks after 100 updates.
\begin{atab}{37}{One trajectory, two resolutions}{The number of latent times stays fixed. Group width is $\lceil\sqrt n\rceil$. The last row bounds routed positions alone.}{lrr}
Quantity & Stage 1 & Stage 2\\\midrule
Latent grid &$361\times6\times10$&$361\times12\times20$\\
Denoising steps &8&3\\
Video self-attention calls &384&144\\
Tokens &21,660&86,640\\
Group width &148&295\\
Groups scored per query &147&294\\
Routed token cap &1,536&1,536\\
\end{atab}
Each update spans the full 2,881-frame shot. Moving to the second stage quadruples token count and multiplies dense pairs by sixteen. Group scores per query increase from 147 to 294. The fixed cap permits individual routing of up to 1.77\% of full-resolution tokens in addition to local and pooled inputs. The number of distinct routed positions can be smaller.

\balance
\ass{E.16}{Subject persistence and motion}
The prompt calls for sustained travel. We compare sampled frames with the opening frame using DINOv2~\src{dino}{15}, and measure red area and centroid displacement as proxies for train visibility and motion (Appendix~\hyperref[E.5]{E.5}).
\begin{atab}{38}{Persistence and motion in one train scene}{Motion uses the original motion networks. Step 100 uses the trained expansion. Red area counts pixels on the evaluation grid. Displacement is in pixels per adjacent valid sampled pair.}{lrrr}
Measure& Control & Motion & Step 100\\\midrule
Mean anchor cosine&.7681&.8060&.8247\\
Final anchor cosine&.4300&.5208&.5505\\
Color consistency&.9091&.9161&.8884\\
Mean red area&31.85&113.73&91.61\\
Red centroid displacement&.5491&.6566&.7472\\
Frame difference&.02181&.00979&.01014\\
Peak cut score&.2364&.1579&.2220\\
\end{atab}

The motion variant increases mean red area from 31.85 to 113.73 and displacement from 0.5491 to 0.6566 pixels. Whole-image frame difference falls from 0.02181 to 0.00979. Visually the train is easier to distinguish, with limited apparent travel across the bridge. Snow and background texture also change in the control. We have no region-specific decomposition of these changes or camera motion. The missing sampling stride precludes a displacement rate per decoded frame.

\begin{figure}[htb]
\noindent\textcolor{pine}{\rule{\linewidth}{.8pt}}\par
\noindent\textbf{Algorithm 2. Motion-conditioned retrieval}\par
\smallskip{\small
\noindent\textit{Inputs.} Projected video queries, keys and values, latent grid and base reducer.
\begin{enumerate}[leftmargin=15pt,itemsep=3pt]
\item Restore the grid from head-averaged keys. Estimate soft assignments, foreground confidence and identity features.
\item Compute Eq.~\eqref{eq:position} at each time. Advance the recurrent state and record slot position and velocity.
\item Project token descriptors into query and key routing spaces. Sum and normalize key descriptors per group and form both pairs in Eq.~\eqref{eq:pools}.
\item Rank groups by Eq.~\eqref{eq:route} for each query. Expand in order within the group and position limits.
\item Score candidates per head. Add local, object and memory inputs. Apply source scales, offsets and the reducer cap before normalizing.
\end{enumerate}}
\noindent\textcolor{pine}{\rule{\linewidth}{.5pt}}
\end{figure}

\smallskip
\ass{E.17}{Effect of additional training}
Across two segments and four noise levels, position error falls by 38.6\% while velocity and acceleration errors change by less than 0.5\%. In the train scene the wider trained variant gives the highest mean and final anchor cosines. Relative to the original motion model, final anchor cosine rises from 0.5208 to 0.5505. Mean red area falls by 19.45\% and runtime increases by 10.53\% using unrounded records. Color consistency falls from 0.9161 to 0.8884. Adjacent sampled-frame cosine rises from 0.8445 to 0.8536. The original motion variant has the highest red area and shortest time among these three runs.

\end{document}